\documentclass[10pt,twocolumn,letterpaper]{article}

\PassOptionsToPackage{table}{xcolor}

\usepackage[pagenumbers]{cvpr} %

\usepackage{multirow}

\AtBeginDocument{}

\definecolor{best}{RGB}{252,152,152}
\definecolor{second}{RGB}{252,204,152}
\definecolor{third}{RGB}{252,248,172}

\newcommand{\Best}[1]{\cellcolor{best}#1}
\newcommand{\Second}[1]{\cellcolor{second}#1}
\newcommand{\Third}[1]{\cellcolor{third}#1}

\newcommand{\BestCap}[1]{\begingroup\setlength{\fboxsep}{1pt}\colorbox{best}{#1}\endgroup}
\newcommand{\SecondCap}[1]{\begingroup\setlength{\fboxsep}{1pt}\colorbox{second}{#1}\endgroup}
\newcommand{\ThirdCap}[1]{\begingroup\setlength{\fboxsep}{1pt}\colorbox{third}{#1}\endgroup}

\newcommand{\Up}{$^{\uparrow}$}
\newcommand{\Down}{$^{\downarrow}$}
\newsavebox{\HdBox}

\makeatletter
\newsavebox{\HdHead}
\newcommand{\HdMinGap}{0.16667em}
\newcount\Hd@idx \newcount\Hd@grp \newcount\Hd@ngrp \newcount\Hd@i \newcount\Hd@a \newcount\Hd@b
\newdimen\Hd@x \newdimen\Hd@L \newdimen\Hd@lim
\newif\ifHd@measure
\newcommand{\HdTable}[3]{%
  \global\Hd@measuretrue\global\Hd@idx=0 \global\Hd@grp=0
  \setlength{\tabcolsep}{0pt}\sbox0{#1}%
  \global\Hd@ngrp=\Hd@grp
  \setlength{\tabcolsep}{\dimexpr(#2-\wd0)/#3\relax}%
  \Hd@overhangs
  \global\Hd@measurefalse\global\Hd@idx=0 \global\Hd@grp=0
  #1%
  \gdef\Hd@OLf{0pt}\gdef\Hd@ORf{0pt}\gdef\Hd@OLm{0pt}\gdef\Hd@ORm{0pt}\gdef\Hd@OLl{0pt}\gdef\Hd@ORl{0pt}}

\gdef\Hd@OLf{0pt}\gdef\Hd@ORf{0pt}\gdef\Hd@OLm{0pt}\gdef\Hd@ORm{0pt}\gdef\Hd@OLl{0pt}\gdef\Hd@ORl{0pt}
\newdimen\Hd@ov
\def\Hd@overhangs{\begingroup
  \Hd@b=0
  \loop\ifnum\Hd@b<\Hd@ngrp \advance\Hd@b 1
    \global\Hd@grp=\Hd@b \global\Hd@idx=\Hd@get S\Hd@b\relax
    \begingroup\Hd@layout
      \Hd@ov=\dimexpr0pt-(\Hd@get C\Hd@a+\Hd@get D\Hd@a-(\Hd@get W\Hd@a)/2)\relax
      \ifdim\Hd@ov<0pt \Hd@ov=0pt\fi \Hd@put P\Hd@grp{\the\Hd@ov}%
      \Hd@ov=\dimexpr\Hd@get C\Hd@b+\Hd@get D\Hd@b+(\Hd@get W\Hd@b)/2+\Hd@get A\Hd@b-\Hd@x+2\tabcolsep\relax
      \ifdim\Hd@ov<0pt \Hd@ov=0pt\fi \Hd@put Q\Hd@grp{\the\Hd@ov}%
    \endgroup
  \repeat
  \Hd@b=1
  \loop\ifnum\Hd@b<\Hd@ngrp
    \Hd@i=\Hd@b \advance\Hd@i 1
    \Hd@ov=\dimexpr\Hd@get Q\Hd@b+\Hd@get P\Hd@i-(2\tabcolsep+\GroupGap-\GroupRuleGap)\relax
    \ifdim\Hd@ov>0pt
      \Hd@L=\dimexpr\Hd@get Q\Hd@b-\Hd@ov/2\relax \Hd@lim=\dimexpr\Hd@get P\Hd@i-\Hd@ov/2\relax
      \ifdim\Hd@L<0pt \Hd@lim=\dimexpr\Hd@lim+\Hd@L\relax \Hd@L=0pt\fi
      \ifdim\Hd@lim<0pt \Hd@L=\dimexpr\Hd@L+\Hd@lim\relax \Hd@lim=0pt\fi
      \Hd@put Q\Hd@b{\the\Hd@L}\Hd@put P\Hd@i{\the\Hd@lim}%
    \fi
    \advance\Hd@b 1
  \repeat
  \Hd@b=0
  \loop\ifnum\Hd@b<\Hd@ngrp \advance\Hd@b 1
    \edef\Hd@pos{\ifnum\Hd@b=1 f\else\ifnum\Hd@b=\Hd@ngrp l\else m\fi\fi}%
    \expandafter\xdef\csname Hd@OL\Hd@pos\endcsname{\Hd@get P\Hd@b}%
    \expandafter\xdef\csname Hd@OR\Hd@pos\endcsname{\Hd@get Q\Hd@b}%
  \repeat\endgroup}
\newcommand{\HdAuto}{\@ifstar{\Hd@cell1}{\Hd@cell0}}
\newcommand{\HdHang}[1]{\Hd@boxes{#1}\makebox[\wd\Hd@text][l]{\usebox\HdHead}}
\def\Hd@get#1#2{\csname Hd@#1\number#2\endcsname}
\def\Hd@put#1#2#3{\expandafter\xdef\csname Hd@#1\number#2\endcsname{#3}}
\newsavebox{\Hd@text}
\def\Hd@noarrow{}
\def\Hd@boxes#1{\sbox\Hd@text{\let\Up\Hd@noarrow\let\Down\Hd@noarrow #1}\sbox\HdHead{\scriptspace=0pt #1}}
\def\Hd@cell#1#2#3{%
  \sbox\HdBox{#3}\Hd@boxes{#2}%
  \global\advance\Hd@idx 1
  \ifnum#1=1 \global\advance\Hd@grp 1 \fi
  \ifHd@measure
    \Hd@put W\Hd@idx{\the\wd\Hd@text}\Hd@put A\Hd@idx{\the\dimexpr\wd\HdHead-\wd\Hd@text\relax}%
    \Hd@put T\Hd@idx{\the\wd\HdBox}%
    \ifnum#1=1 \Hd@put S\Hd@grp{\the\Hd@idx}\fi
    \Hd@put E\Hd@grp{\the\Hd@idx}%
    \makebox[\wd\HdBox]{}%
  \else
    \ifnum#1=1 \Hd@layout\fi
    \makebox[\wd\HdBox]{\makebox[0pt]{\hspace*{2\dimexpr\Hd@get D\Hd@idx\relax}\makebox[\wd\Hd@text][l]{\usebox\HdHead}}}%
  \fi}
\def\Hd@layout{%
  \Hd@a=\Hd@idx \Hd@b=\Hd@get E\Hd@grp\relax
  \ifnum\Hd@grp=1 \Hd@lim=\dimexpr-2\tabcolsep+\HdMinGap\relax
  \else \Hd@lim=\dimexpr(\HdMinGap-2\tabcolsep-\GroupGap)/2\relax\fi
  \Hd@x=0pt \Hd@i=\Hd@a
  \loop
    \Hd@put C\Hd@i{\the\dimexpr\Hd@x+(\Hd@get T\Hd@i)/2\relax}%
    \Hd@L=\dimexpr\Hd@get C\Hd@i-(\Hd@get W\Hd@i)/2\relax
    \ifdim\Hd@L<\Hd@lim \Hd@L=\Hd@lim\fi
    \Hd@put L\Hd@i{\the\Hd@L}%
    \Hd@lim=\dimexpr\Hd@L+\Hd@get W\Hd@i+\Hd@get A\Hd@i+\HdMinGap\relax
    \Hd@x=\dimexpr\Hd@x+\Hd@get T\Hd@i+2\tabcolsep\relax
  \ifnum\Hd@i<\Hd@b \advance\Hd@i 1 \repeat
  \ifnum\Hd@grp=\Hd@ngrp \Hd@lim=\dimexpr\Hd@x-\tabcolsep\relax
  \else \Hd@lim=\dimexpr\Hd@x-2\tabcolsep+(2\tabcolsep+\GroupGap-\HdMinGap)/2\relax\fi
  \Hd@i=\Hd@b
  \loop
    \Hd@L=\Hd@get L\Hd@i\relax
    \ifdim\dimexpr\Hd@L+\Hd@get W\Hd@i+\Hd@get A\Hd@i\relax>\Hd@lim \Hd@L=\dimexpr\Hd@lim-\Hd@get W\Hd@i-\Hd@get A\Hd@i\relax\fi
    \Hd@put D\Hd@i{\the\dimexpr\Hd@L+(\Hd@get W\Hd@i)/2-\Hd@get C\Hd@i\relax}%
    \Hd@lim=\dimexpr\Hd@L-\HdMinGap\relax
  \ifnum\Hd@i>\Hd@a \advance\Hd@i -1 \repeat
  \Hd@lim=\maxdimen \Hd@i=\Hd@b
  \loop
    \Hd@L=\dimexpr\Hd@get C\Hd@i-(\Hd@get W\Hd@i)/2\relax
    \ifdim\dimexpr\Hd@L+\Hd@get W\Hd@i+\Hd@get A\Hd@i\relax>\Hd@lim \Hd@L=\dimexpr\Hd@lim-\Hd@get W\Hd@i-\Hd@get A\Hd@i\relax\fi
    \Hd@put D\Hd@i{\the\dimexpr(\Hd@get D\Hd@i+\Hd@L+(\Hd@get W\Hd@i)/2-\Hd@get C\Hd@i)/2\relax}%
    \Hd@lim=\dimexpr\Hd@L-\HdMinGap\relax
  \ifnum\Hd@i>\Hd@a \advance\Hd@i -1 \repeat}
\makeatother
\newcommand{\GroupGap}{3pt}
\newcommand{\GroupRuleGap}{0.5em}%
\makeatletter
\newcommand{\SetMaxWidth}[2]{\setlength{#1}{0pt}\@for\Hd@tmp:=#2\do{%
  \settowidth{\dimen@}{\Hd@tmp}\ifdim\dimen@>#1\setlength{#1}{\dimen@}\fi}}
\makeatother
\makeatletter
\def\Grp@L#1{\csname Grp@L@#1\endcsname}\def\Grp@R#1{\csname Grp@R@#1\endcsname}
\def\Grp@L@f{\tabcolsep}\def\Grp@L@m{0pt}\def\Grp@L@l{0pt}
\def\Grp@R@f{\dimexpr2\tabcolsep+\GroupGap\relax}\def\Grp@R@m{\dimexpr2\tabcolsep+\GroupGap\relax}\def\Grp@R@l{\tabcolsep}
\newcommand{\GroupHead}[3]{\multicolumn{#2}{@{\hskip\GroupL{#1}}c@{\hskip\GroupR{#1}}}{#3}}
\newcommand{\GroupL}[1]{\dimexpr\Grp@L{#1}-\csname Hd@OL#1\endcsname\relax}\newcommand{\GroupR}[1]{\dimexpr\Grp@R{#1}-\csname Hd@OR#1\endcsname\relax}
\makeatother
\newlength{\ColMN}\newlength{\ColTT}\newlength{\ColDB}
\newcommand{\SceneWidths}{%
  \SetMaxWidth{\ColMN}{bicycle,flowers,garden,stump,treehill,room,counter,kitchen,bonsai,0000}%
  \SetMaxWidth{\ColTT}{truck,train,0000,\makebox[0.5\width]{\textbf{Tanks\&Temples}}}%
  \SetMaxWidth{\ColDB}{drjohnson,playroom,0000,\makebox[0.5\width]{\textbf{Deep Blending}}}}

\newcommand{\CMidrule}{\midrule}
\newcommand{\CBottomrule}{\bottomrule}

\newcommand{\TablePad}{0.30em}
\newcommand{\TableHeadPad}{0.40em}
\makeatletter
\newsavebox{\TabBodyStrut}
\newif\ifTabBody
\newcommand{\TabStrut}{%
  \sbox\TabBodyStrut{\vrule\@width\z@
    \@height\dimexpr\fontcharht\font`\0+\TablePad\relax \@depth\TablePad}%
  \setbox\strutbox\hbox{\vrule\@width\z@
    \@height\dimexpr\fontcharht\font`\0+\TableHeadPad\relax \@depth\TableHeadPad}%
  \def\arraystretch{1}\global\TabBodyfalse}
\let\TabOrigMidrule\midrule
\def\midrule{\ifTabBody\expandafter\TabOrigMidrule\else\expandafter\TabHeadRule\fi}
\def\TabHeadRule{\TabOrigMidrule
  \noalign{\global\TabBodytrue\global\setbox\@arstrutbox\copy\TabBodyStrut}}
\newcommand{\TabHeadAgain}{\noalign{\global\TabBodyfalse\global\setbox\@arstrutbox\copy\strutbox}}
\let\TabStrutHook\relax
\AtBeginEnvironment{table}{\let\TabStrutHook\TabStrut}
\AtBeginEnvironment{table*}{\let\TabStrutHook\TabStrut}
\AtBeginEnvironment{tabular}{\TabStrutHook}
\makeatother

\definecolor{cvprblue}{rgb}{0.21,0.49,0.74}
\usepackage[pagebackref,breaklinks,colorlinks,allcolors=cvprblue]{hyperref}

\hypersetup{pdftitle={InstantGS: Redesigning 3D Gaussian Splatting for Subsecond Training},pdfauthor={Jongyoon Kim, Jungdam Won}}

\title{InstantGS: Redesigning 3D Gaussian Splatting for Subsecond Training}

\author{Jongyoon Kim\\
Seoul National University\\
{\tt\small jongyoon@imo.snu.ac.kr}
\and
Jungdam Won\\
Seoul National University\\
{\tt\small jungdam@imo.snu.ac.kr}
}

\begin{document}
\twocolumn[{%
  \renewcommand\twocolumn[1][]{#1}%
  \maketitle
  \begin{center}
    \centering
    \includegraphics[width=\textwidth]{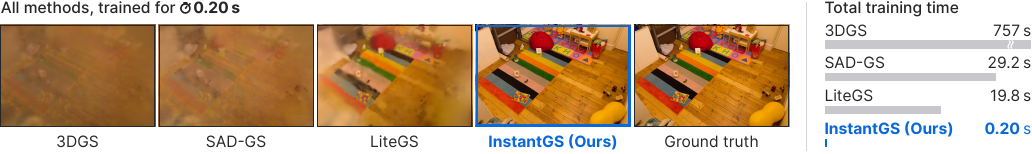}
    \captionof{figure}{\textbf{InstantGS} trains the scene in under a second. All methods are trained on the Deep Blending playroom scene for the same duration: 0.20 seconds, the time InstantGS takes to finish. Total training times for each method are shown on the right.}
    \label{fig:teaser}
  \end{center}%
}]
\begin{abstract}
3D Gaussian Splatting (3DGS) renders photorealistic scenes in real time, yet per-scene training remains a bottleneck for interactive reconstruction. We present InstantGS, a system that enables subsecond training without pretrained reconstruction models through a coordinated redesign of 3DGS optimization and GPU execution. We introduce evidence-guided density control, which selectively creates and prunes Gaussians using statistics accumulated during training, reducing the number of Gaussians rendered and updated without additional rendering. Complementary systems optimizations reduce synchronization, memory traffic, and redundant computation throughout the training pipeline, while efficient multi-view rasterization enables larger batches and fewer optimization iterations. On a single RTX 5090 GPU, our method achieves average training times of 0.22--0.45 seconds across three standard benchmarks, providing a 1300--4000$\times$ speedup over the original 3DGS and 66--92$\times$ over LiteGS at comparable rendering quality. InstantGS also accelerates online reconstruction of static scenes and enables real-time streaming 4D reconstruction of dynamic scenes.
Project page: \href{https://jonggul2.github.io/instantgs/}{\texttt{https://jonggul2.github.io/instantgs/}}
\end{abstract}

\section{Introduction}
\label{sec:intro}

Reconstructing photorealistic 3D scenes from multi-view images enables real-world environments to be captured, explored, and reused in digital form. This capability supports applications ranging from virtual and augmented reality to visual effects and digital twins, where captured scenes must be rendered faithfully from previously unseen viewpoints.

Neural radiance fields (NeRF)~\cite{Mildenhall2020NeRF} substantially advanced reconstruction quality by learning continuous scene representations that synthesize highly realistic novel views. However, their reliance on neural volume rendering makes both training and rendering computationally expensive. 3D Gaussian Splatting (3DGS)~\cite{Kerbl2023GaussianSplatting} subsequently combined an explicit Gaussian representation with efficient differentiable rasterization, making high-quality novel view synthesis possible at real-time frame rates.

Real-time rendering, however, does not make scene reconstruction real time. Each new scene still requires optimizing its Gaussian representation from the input images. Recent acceleration methods have reduced this cost substantially, yet optimizing a scene still commonly takes tens to hundreds of seconds~\cite{Liao2026LiteGS,Lyu2026SADGS,Ren2026FastGS,Liu2026ShorterSplatting,Mallick2024Taming3DGS,Chen2025DashGaussian,Hahlbohm2026FasterGS}. Consequently, reconstruction typically remains separated from image capture as an offline processing stage.

This delay limits applications that need reconstruction feedback as images are acquired. During interactive capture, users must assess reconstruction quality, identify missing coverage, and choose additional viewpoints. When optimization takes tens of seconds or longer, feedback arrives too late to guide capture continuously and may require revisiting the scene later. Bringing optimization to real-time speeds would allow users to inspect and refine a reconstruction as they acquire images, reducing repeated capture attempts and shortening the turnaround for creating immersive content.

Existing acceleration techniques reduce optimization iterations~\cite{Lyu2026SADGS,Fang2026MiniSplatting2,Kotovenko2026EDGS,Hoellein20253DGSLM,Lan20253DGS2,Pehlivan2026LMRS}, the cost of processing Gaussians~\cite{RotaBulo2024Revising,Mallick2024Taming3DGS,Kheradmand2024GSasMCMC,Fang2024MiniSplatting,Wang2025SteepGS,Zhang2025GaussianSpa,Ren2026FastGS,Chen2025DashGaussian,Hanson2025SpeedySplat,Dhiman2026TurboGS,Liu2026ShorterSplatting,Li2026SkipGS}, and the execution time of individual GPU kernels~\cite{Durvasula2025ARC,Ye2025Gsplat,Hahlbohm2026FasterGS,Liao2026LiteGS,Chen2026VkSplat}. Pretrained models offer another route to fast reconstruction by predicting scene representations directly from images~\cite{Charatan2024pixelSplat,Chen2024MVSplat,Jiang2025AnySplat,Ren2026TokenGS,Xu2026ReSplat}, but their quality can degrade on scenes outside the training distribution. Fast per-scene optimization without pretraining therefore remains an important goal.

Achieving this goal requires addressing the computation and execution of the entire training pipeline. Beyond the cost of individual operations, training incurs substantial overhead from memory traffic, kernel launches, and synchronization across pipeline stages. As individual operations become faster, these costs increasingly constrain further acceleration, motivating a coordinated redesign of how the pipeline stores data, executes computation, and performs optimization.

To this end, we present \textit{InstantGS}, a system that redesigns the 3DGS training and rendering pipeline to accelerate per-scene optimization without pretraining. We jointly optimize computation, memory access, and GPU execution throughout the pipeline. On Mip-NeRF360, our method trains a scene in 0.45 seconds on average, over 1800$\times$ faster than the original 3DGS and 66$\times$ faster than LiteGS~\cite{Liao2026LiteGS}, while maintaining comparable rendering quality. We further demonstrate the broader applicability of InstantGS by integrating its optimizations into existing online reconstruction systems for both static and dynamic scenes. These optimizations provide faster feedback during capture for static scenes and enable real-time streaming 4D reconstruction for dynamic scenes.

\section{Related Work}
\label{sec:related}

We review methods that accelerate per-scene 3DGS optimization without relying on pretrained reconstruction models.

\subsection{Algorithmic Acceleration}
\label{subsec:accel}

Algorithmic approaches accelerate 3DGS training by modifying density control, rendering strategies, or optimization procedures to reduce the work required for reconstruction.

\paragraph{Densification and pruning.}
The cost of an iteration is strongly influenced by the number of Gaussians, which 3DGS~\cite{Kerbl2023GaussianSplatting} adjusts by adaptive density control, adding Gaussians where the view-space positional gradient is large (i.e., densification) while removing those whose opacity is low (i.e., pruning).
Recent work identifies under-reconstructed regions more accurately~\cite{RotaBulo2024Revising,Mallick2024Taming3DGS,Wang2025SteepGS,Dhiman2026TurboGS,Liao2026LiteGS,Ren2026FastGS} and caps the number of Gaussians under a budget~\cite{RotaBulo2024Revising,Mallick2024Taming3DGS,Chen2025DashGaussian,Kheradmand2024GSasMCMC,Zhang2025GaussianSpa}.
SAD-GS~\cite{Lyu2026SADGS} instead uses local image frequency to add Gaussians.
EDGS~\cite{Kotovenko2026EDGS} skips densification entirely by dense initialization from triangulated image correspondences.
Pruning removes redundant Gaussians, identified by how much they contribute to the rendering~\cite{Fan2024LightGaussian,Fang2024MiniSplatting} or by their second-order sensitivity to the reconstruction error over the training views~\cite{Hanson2025PUP3DGS,Hanson2025SpeedySplat}.

\paragraph{Rendering work.}
The rendering cost of an iteration is proportional to the number of Gaussians and the number of Gaussian--tile pairs.
DashGaussian~\cite{Chen2025DashGaussian} renders fewer pixels by raising the resolution progressively, and Turbo-GS~\cite{Dhiman2026TurboGS} by rendering only a dilated subset of each image.
ShorterSplatting~\cite{Liu2026ShorterSplatting} shrinks the Gaussians so that each one covers fewer tiles.
Speedy-Splat~\cite{Hanson2025SpeedySplat} computes the exact set of tiles each Gaussian covers.
SkipGS~\cite{Li2026SkipGS} skips the backward pass for views whose loss has stabilized.

\paragraph{Optimizers.}
3DGS is optimized with Adam~\cite{Kingma2015Adam}, which often takes many steps and updates every Gaussian at each one.
Second-order methods take far fewer, but each step must solve the normal equations.
3DGS-LM~\cite{Hoellein20253DGSLM} makes them affordable by caching the rasterizer's intermediate gradients, and LM-RS~\cite{Pehlivan2026LMRS} by keeping the solver matrix-free and sampling views and pixels.
3DGS\textsuperscript{2}~\cite{Lan20253DGS2} avoids a global linear solve, solving a small Newton system per attribute.
Taming-3DGS~\cite{Mallick2024Taming3DGS} instead makes each step cheaper, skipping the Gaussians not visible in the current view, and AdamW-GS~\cite{Ding2026AdamWGS} restores the quality this costs by periodically decaying the optimizer states.

\subsection{Systems Optimization}
\label{subsec:exec}

Complementary approaches improve the execution efficiency of 3DGS training through GPU parallelization, memory organization, and kernel design.
ARC~\cite{Durvasula2025ARC} reduces the atomic contention of gradient accumulation with warp-level reduction, and Taming-3DGS~\cite{Mallick2024Taming3DGS} reduces it by parallelizing the backward pass per splat.
Faster-GS~\cite{Hahlbohm2026FasterGS} fuses the optimizer into the rasterizer's backward pass, while LiteGS~\cite{Liao2026LiteGS} sorts Gaussians into Morton-ordered clusters for locality and gives each tile a single warp.
Others reimplement the whole pipeline, gsplat~\cite{Ye2025Gsplat} as a modular library with optimized CUDA kernels and VkSplat~\cite{Chen2026VkSplat} in Vulkan compute, which runs across GPU vendors.

Optimizing individual kernels does not necessarily address all overhead across the training loop, including kernel launches, CPU--GPU synchronization, and intermediate data movement. Inspired by InstantMimic~\cite{Choi2026InstantMimic}, which adopts a GPU-native training design for deep reinforcement learning, we redesign execution across the entire 3DGS training loop. InstantGS combines this approach with algorithmic and memory optimizations to reduce computation, memory traffic, and execution overhead throughout the pipeline.

\section{Method}
\label{sec:method}

\begin{figure*}[t]
  \centering
  \includegraphics[width=\textwidth]{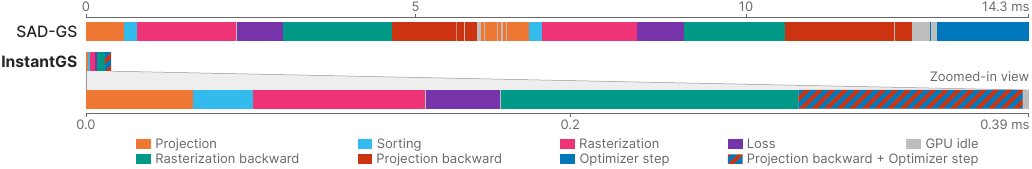}
  \caption{\textbf{Timeline of one training iteration.} SAD-GS and InstantGS process the same two-view batch of the bonsai scene. SAD-GS repeats the forward and backward passes for each view, whereas InstantGS runs each pass once for both views. Colors indicate training stages, and gray gaps indicate GPU idle time.}
  \label{fig:timeline}
\end{figure*}

Our method accelerates 3DGS training by reducing the work required for scene optimization and improving the efficiency of its GPU execution. Building on an accelerated base pipeline (Sec.~\ref{sec:method:adopted}), our algorithmic contribution is evidence-guided density control, which reduces the Gaussian workload through selective child creation and optimizer-guided pruning (Sec.~\ref{sec:method:alg}). Complementary systems optimizations reorganize training-loop execution, Gaussian storage and updates, and rasterization and loss computation to reduce memory traffic, synchronization, and redundant computation (Sec.~\ref{sec:method:sys}). We further adapt the training recipe to exploit efficient multi-view execution with larger batches and fewer optimization iterations (Sec.~\ref{sec:method:training}). Together, these components enable subsecond training on average. \Cref{fig:timeline} shows the resulting improvement in GPU execution.

\subsection{Base Training Pipeline}
\label{sec:method:adopted}

We construct a base pipeline that combines rapid convergence with efficient Gaussian processing. We build on SAD-GS~\cite{Lyu2026SADGS}, whose structure-aware densification reconstructs scenes in a few thousand iterations. To improve Gaussian refinement, we incorporate Improved-GS's Long-Axis Split~\cite{Deng2026ImprovedGS} and GDAGS's weighting toward Gaussians with conflicting pixel gradients~\cite{Zhou2026GDAGS}.
To reduce per-iteration cost, we adopt LiteGS's Morton sorting, heavy-first tile scheduling, removal of never-visible Gaussians, and $16\times8$ raster tiles with half-precision blending~\cite{Liao2026LiteGS}. Parameter updates are restricted to visible Gaussians following Taming-3DGS~\cite{Mallick2024Taming3DGS}, while AdamW-GS's decoupled attribute regularization~\cite{Ding2026AdamWGS} is applied to scales to support reconstruction quality.
We further reduce early rendering cost by progressively increasing the training resolution from one-quarter to one-half and then to full resolution, following ResGS~\cite{Lyu2025ResGS}. To encourage shorter per-pixel Gaussian lists, we regularize opacities toward zero or one using the binary entropy employed by SuGaR~\cite{Guedon2024SuGaR}, pursuing ShorterSplatting's objective~\cite{Liu2026ShorterSplatting} through a different regularizer. This integrated pipeline provides the foundation for our subsequent algorithmic and systems redesign.

\subsection{Algorithmic Acceleration}
\label{sec:method:alg}

Density control must balance the computational cost of maintaining Gaussians against their contribution to reconstruction quality. We introduce evidence-guided density control, which creates children where refinement is needed and prunes existing Gaussians according to the estimated loss increase caused by their removal. The algorithm combines selective child creation with optimizer-guided pruning, using statistics accumulated during optimization to make both decisions without additional rendering.

\begin{figure}[t]
  \centering
  \includegraphics[width=\columnwidth]{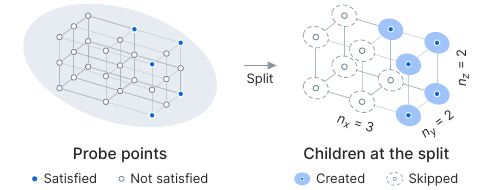}
  \caption{\textbf{Densification with probe points.} During training, each Gaussian collects its statistics on a fixed $3 \times 3 \times 3$ lattice of probe points. At the split, children are created only where the probe points satisfy the criteria.}
  \label{fig:density}
\end{figure}

\paragraph{Selective child creation.}
SAD-GS~\cite{Lyu2026SADGS} splits a Gaussian whose projected extent exceeds the local texture wavelength, estimated from precomputed structure tensor maps of the training images. It subdivides the Gaussian independently along each principal axis into a regular grid of $n_x \times n_y \times n_z$ children in a single step. We instead create only those children where local evidence indicates a need for further refinement. Since candidate child positions are determined only at the split, we accumulate statistics beforehand on a fixed $3 \times 3 \times 3$ lattice of probe points placed at approximate child locations (see Fig.~\ref{fig:density}). A child is created only if its associated probe satisfies the parent's split criterion and indicates substantial remaining reconstruction error. As a proxy for this error, we use the loss-gradient magnitude $\lVert\partial\mathcal{L}/\partial\mathbf{C}\rVert_1$ at each probe's projected pixel, relative to the lattice average, where $\mathbf{C}$ is the rendered color.

\paragraph{Optimizer-guided pruning.}
As in 3DGS~\cite{Kerbl2023GaussianSplatting}, the base pipeline prunes Gaussians with low opacity.
We also prune the Gaussians whose removal causes the smallest increase in the training loss $\mathcal{L}$.
Since removing Gaussian $i$ is equivalent to setting its opacity $o_i$ to zero, we approximate the resulting loss increase $\Delta\mathcal{L}_i$ by a second-order Taylor expansion in $o_i$,
\begin{equation}
\label{eq:prune_taylor}
\Delta\mathcal{L}_i = \mathcal{L}\big|_{o_i=0} - \mathcal{L} \approx -\frac{\partial\mathcal{L}}{\partial o_i}\,o_i + \frac{1}{2}\,H_i\,o_i^2,
\end{equation}
where $H_i = \partial^2\mathcal{L}/\partial o_i^2$ is the Hessian of $\mathcal{L}$ with respect to $o_i$.
Assuming convergence (i.e., near a stationary point), the first-order term vanishes, leaving $\Delta\mathcal{L}_i \approx \frac{1}{2} H_i o_i^2$.
The Fisher approximation estimates this Hessian by the mean squared gradient over the training views, but computing this mean directly would require rendering every view at each pruning step.
We instead use the second moment $v_i$ that the optimizer already maintains, a moving average of squared opacity gradients over the training iterations.

Note that the optimizer operates on the pre-sigmoid parameter $\tilde{o}_i$, where $o_i = \sigma(\tilde{o}_i)$. Using $\partial o_i/\partial\tilde{o}_i=o_i(1-o_i)$, we obtain
\begin{equation}
\label{eq:prune_score}
\begin{aligned}
\Delta\mathcal{L}_i
&\approx \frac{1}{2}\,\mathbb{E}\bigl[(\partial\mathcal{L}/\partial o_i)^{2}\bigr]\,o_i^2
= \frac{1}{2}\,\frac{\mathbb{E}\bigl[(\partial\mathcal{L}/\partial\tilde{o}_i)^{2}\bigr]\,o_i^2}{\bigl(o_i(1-o_i)\bigr)^2} \\
&\approx \frac{1}{2}\,\frac{v_i}{(1-o_i)^2}.
\end{aligned}
\end{equation}
At each density-control step, we remove a fraction of the Gaussians with the smallest estimated loss increases.

\subsection{Systems Optimization}
\label{sec:method:sys}

Algorithmic acceleration reduces the workload, but training efficiency also depends on how that workload is executed on the GPU. We address the remaining execution costs through a coordinated redesign of GPU execution across the training pipeline. These systems optimizations reduce kernel launch overhead, CPU--GPU synchronization, memory traffic, and workload imbalance.

\subsubsection{Reducing Training Overhead}
\label{sec:method:sys:training}

In the base pipeline, many training operations execute as small, separately launched kernels, interleaved with CPU reads and repeated setup. These execution costs persist even when the underlying computation is inexpensive. We reduce this overhead by consolidating operations, avoiding unnecessary synchronization and computation, and reusing data across iterations.

\paragraph{Kernel fusion.}
Many fine-grained PyTorch operations launch separate kernels and pass intermediate results through GPU memory. We fuse parameter activations, densification statistics, and density-control operations into custom CUDA kernels, reducing both launch overhead and intermediate memory traffic. We also apply the same strategy to SAD-GS's structure-tensor precomputation.

\paragraph{CPU--GPU synchronization.}
Reading GPU results back to the CPU forces synchronization and interrupts asynchronous execution. We keep intermediate results for visibility selection and density control on the GPU, avoiding their per-iteration readback to the CPU.

\paragraph{CUDA graphs.}
Even after kernel fusion, dispatching the remaining kernels individually incurs CPU overhead at each iteration. We group reusable kernel sequences into CUDA graphs and replay them across iterations. When the Gaussian count changes, we update the affected grid dimensions and kernel arguments without rebuilding the graphs.

\paragraph{Avoiding unnecessary computation.}
We observe that some operations run even when their outputs are unused. Specifically, we skip projection for Gaussians outside the view frustum and collect frequency and densification statistics only when required.

\paragraph{Precomputation and reuse.}
The base pipeline repeatedly copies or allocates tensors for camera matrices, ground-truth images, and rasterization buffers. We prepare these tensors once and reuse them across iterations, reducing repeated setup and allocation costs.

\subsubsection{Gaussian Storage and Parameter Updates}
\label{sec:method:sys:storage}

Training repeatedly moves Gaussian parameters, gradients, and optimizer states through GPU memory, while changes in Gaussian count trigger additional allocation and copying. This data movement remains costly even after execution overhead is reduced. We redesign Gaussian storage and parameter updates to reduce memory traffic, improve access locality, and avoid unnecessary intermediate storage.

\paragraph{Precision and memory layout.}
The base pipeline stores Gaussian parameters, gradients, and optimizer states in FP32. We reduce their memory footprint by storing the higher-degree spherical harmonics (SH) coefficients in MXINT8 and optimizer states in MXFP8~\cite{Rouhani2023Microscaling}, with a shared scale for each block of 32 consecutive Gaussians. We also transpose the degree-1--3 SH coefficient array of $N$ Gaussians from $N \times 45$ to $45 \times N$, so that threads processing consecutive Gaussians access consecutive memory addresses.

\paragraph{Fused parameter updates.}
The base pipeline writes parameter gradients to GPU memory and reads them back in a separate optimizer step. Inspired by Faster-GS~\cite{Hahlbohm2026FasterGS} and VkSplat~\cite{Chen2026VkSplat}, we fuse parameter updates into the backward pass. Each Gaussian's parameters and optimizer states are updated directly from its gradients, eliminating these intermediate gradient writes and reads. The same update also applies the opacity and scale regularizers.

\paragraph{Preallocated memory.}
We preallocate storage for Gaussian parameters, optimizer states, and densification statistics with spare capacity, expanding it only when that capacity is exhausted. We also reorganize this storage only once per density-control step, after both densification and pruning, reducing repeated copying as the Gaussian count changes.

\subsubsection{Rasterization and Loss Computation}
\label{sec:method:sys:raster}

Rasterization must accommodate dynamic workloads and uneven costs across tiles, making efficient GPU execution difficult. Separate passes for each view and CPU-dependent buffer management introduce further overhead. We restructure rasterization and loss computation to reduce synchronization, balance work across the GPU, and make multi-view batches efficient.

\paragraph{Sorting.}
The number of Gaussian--tile pairs varies across iterations. The base pipeline reads this count back to the CPU for buffer allocation and radix sorting, forcing synchronization at every iteration. We preallocate these buffers with spare capacity and use a radix sort that reads the count directly from GPU memory. We also pack the Gaussian index, tile index, and quantized depth~\cite{Chen2026VkSplat} into a single 64-bit key, eliminating the separate value array. Together with the other changes in Sec.~\ref{sec:method:sys}, this removes CPU--GPU synchronization from each training iteration, allowing it to execute as a single CUDA graph.

\paragraph{Multi-view batches.}
The base pipeline runs separate forward and backward passes for each view, repeating execution overhead within a batch. We treat all views as a single large image, construct one Gaussian--tile pair list, and execute each pass once for the entire batch. This reduces per-view overhead and supports larger batches, enabling optimization with fewer iterations.

\paragraph{Load balancing.}
Following LiteGS~\cite{Liao2026LiteGS}, the base pipeline sorts tiles by their Gaussian--tile pair counts and processes the heaviest first. We instead group tiles with similar counts, retaining an approximate heavy-first order at lower scheduling cost. To expose more parallelism, we distribute the alpha blending of heavy tiles across multiple thread blocks in the forward pass. In the backward pass, multiple warps process different Gaussian segments within each tile. Each warp parallelizes over pixels and starts from the per-pixel blending states saved at its segment boundary during the forward pass.

\paragraph{Half-precision rasterization.}
Building on the half-precision blending adopted from LiteGS~\cite{Liao2026LiteGS}, we compute alpha values for two consecutive Gaussians together in the forward pass using packed half-precision (half2) instructions, each of which operates on two values.

\paragraph{Direct loss gradient.}
The base pipeline uses Taming-3DGS's fused SSIM implementation~\cite{Mallick2024Taming3DGS} and obtains gradients by backpropagating through the loss evaluation. We instead compute the gradient of the complete image-space training loss directly in a single kernel, without explicitly evaluating the scalar loss or storing intermediate tensors. We also use an SSIM window smaller than the standard $11 \times 11$, reducing computation with little effect on reconstruction quality.

\section{Experiments}
\label{sec:experiments}

We evaluate InstantGS on standard benchmarks to assess its training efficiency and rendering quality. Through ablations and GPU profiling, we analyze the contributions of our algorithmic and systems improvements, and further demonstrate the benefits of faster optimization for online reconstruction and real-time streaming 4D reconstruction.

\begin{table*}[t]
  \caption{\textbf{Quantitative comparison on real-world datasets.} The top half compares fast settings and the bottom half high-quality settings. Cells are highlighted as \BestCap{best}, \SecondCap{second best}, and \ThirdCap{third best} within each half. Time is reported in seconds, and N is the number of Gaussians.}
  \label{tab:quant_main}
  \centering

  \footnotesize

  \def\quantbody{%
  \begin{tabular}{@{}l cccccc@{\hskip\dimexpr2\tabcolsep+\GroupGap\relax} cccccc@{\hskip\dimexpr2\tabcolsep+\GroupGap\relax} cccccc}
  \toprule
  \textbf{Dataset}
  & \GroupHead{f}{6}{\textbf{Mip-NeRF360}}
  & \GroupHead{m}{6}{\textbf{Tanks\&Temples}}
  & \GroupHead{l}{6}{\textbf{Deep Blending}} \\
  \cmidrule(l{\GroupL f}r{\GroupR f}){2-7} \cmidrule(l{\GroupL m}r{\GroupR m}){8-13} \cmidrule(l{\GroupL l}r{\GroupR l}){14-19}
  \textbf{Method}   %
  & \HdAuto*{Time\Down}{0000} & \HdAuto{PSNR\Up}{00.00} & \HdAuto{SSIM\Up}{0.000} & \HdAuto{LPIPS\Down}{0.000} & \HdAuto{FPS\Up}{0000} & \HdAuto{N\Down}{0.0M}
  & \HdAuto*{Time\Down}{0000} & \HdAuto{PSNR\Up}{00.00} & \HdAuto{SSIM\Up}{0.000} & \HdAuto{LPIPS\Down}{0.000} & \HdAuto{FPS\Up}{0000} & \HdAuto{N\Down}{0.0M}
  & \HdAuto*{Time\Down}{0000} & \HdAuto{PSNR\Up}{00.00} & \HdAuto{SSIM\Up}{0.000} & \HdAuto{LPIPS\Down}{0.000} & \HdAuto{FPS\Up}{0000} & \HdAuto{N\Down}{0.0M} \\
  \CMidrule
  DashGaussian~\cite{Chen2025DashGaussian} & 162 & \Best{27.68} & \Third{0.817} & \Third{0.220} & 300 & 2.2M & 133 & \Second{24.03} & \Third{0.850} & 0.182 & 376 & 1.2M & 107 & \Third{30.12} & \Second{0.908} & 0.248 & 324 & 2.0M \\
  Taming-3DGS~\cite{Mallick2024Taming3DGS} & 143 & 27.26 & 0.795 & 0.260 & 539 & \Second{0.7M} & 95.6 & \Third{23.77} & 0.836 & 0.210 & \Third{805} & \Second{0.3M} & 98.2 & 29.81 & 0.903 & 0.271 & 820 & \Second{0.3M} \\
  ShorterSplatting~\cite{Liu2026ShorterSplatting} & 101 & 27.27 & 0.812 & 0.222 & 568 & 3.3M & 106 & 23.44 & 0.847 & \Third{0.172} & 533 & 1.8M & 83.4 & 29.44 & 0.898 & \Second{0.244} & 639 & 2.8M \\
  FastGS~\cite{Ren2026FastGS} & 79.3 & \Third{27.51} & 0.798 & 0.261 & \Second{1628} & \Best{0.4M} & \Third{66.2} & \Best{24.11} & 0.842 & 0.209 & \Second{1570} & \Best{0.2M} & 63.1 & 29.97 & 0.904 & 0.267 & \Second{1813} & \Best{0.2M} \\
  SAD-GS~\cite{Lyu2026SADGS} & \Third{40.8} & 27.21 & \Second{0.820} & \Best{0.197} & 322 & 3.5M & 69.8 & 23.54 & \Second{0.857} & \Best{0.147} & 255 & 2.6M & \Third{31.4} & 29.89 & \Second{0.908} & \Best{0.236} & 568 & 1.8M \\
  LiteGS~\cite{Liao2026LiteGS} & \Second{29.5} & \Second{27.57} & 0.815 & 0.228 & \Third{780} & \Third{1.0M} & \Second{35.0} & 23.69 & 0.844 & 0.183 & 599 & 1.0M & \Second{20.3} & \Second{30.16} & \Second{0.908} & \Third{0.247} & \Third{919} & 1.0M \\
  \textbf{InstantGS} & \Best{0.45} & 27.33 & \Best{0.822} & \Second{0.217} & \Best{10105} & 1.5M & \Best{0.38} & 23.60 & \Best{0.858} & \Second{0.171} & \Best{9885} & \Third{0.8M} & \Best{0.22} & \Best{30.20} & \Best{0.910} & 0.252 & \Best{15863} & \Third{0.8M} \\
  \CMidrule
  3DGS~\cite{Kerbl2023GaussianSplatting} & 820 & 27.55 & 0.816 & 0.215 & 222 & \Third{2.7M} & 508 & 23.76 & 0.852 & 0.169 & 267 & 1.6M & 885 & 29.79 & 0.907 & 0.239 & 222 & 2.5M \\
  Faster-GS~\cite{Hahlbohm2026FasterGS} & 168 & 27.54 & 0.817 & 0.213 & \Second{1242} & \Third{2.7M} & 115 & 23.78 & 0.854 & \Third{0.168} & \Second{1171} & \Third{1.5M} & 145 & 29.81 & 0.907 & \Third{0.237} & \Third{1408} & 2.5M \\
  Taming-3DGS (Big) & 367 & 27.84 & \Third{0.822} & \Third{0.208} & 240 & 3.2M & 226 & 24.06 & 0.855 & 0.169 & 333 & 1.8M & 297 & 30.05 & 0.909 & \Second{0.235} & 286 & 2.8M \\
  FastGS (Big) & \Third{134} & \Third{27.86} & 0.820 & 0.217 & \Third{1179} & \Best{1.0M} & \Third{94.6} & \Third{24.33} & \Third{0.857} & 0.174 & \Third{1143} & \Best{0.5M} & \Third{90.0} & \Third{30.26} & \Second{0.911} & 0.240 & \Second{1575} & \Best{0.6M} \\
  LiteGS (Quality) & \Second{91.9} & \Best{28.17} & \Second{0.829} & \Second{0.205} & 731 & \Second{1.1M} & \Second{79.4} & \Second{24.62} & \Second{0.862} & \Second{0.160} & 823 & \Second{0.6M} & \Second{60.1} & \Second{30.35} & \Second{0.911} & \Third{0.237} & 974 & \Best{0.6M} \\
  \textbf{InstantGS (Quality)} & \Best{1.87} & \Best{28.17} & \Best{0.834} & \Best{0.195} & \Best{5251} & 3.3M & \Best{1.34} & \Best{24.64} & \Best{0.874} & \Best{0.146} & \Best{4984} & 1.8M & \Best{0.79} & \Best{30.46} & \Best{0.914} & \Best{0.232} & \Best{10994} & \Third{1.6M} \\
  \CBottomrule
  \end{tabular}%
  }%
  \HdTable{\quantbody}{\textwidth}{37}
\end{table*}

\begin{figure*}[t]
  \centering
  \includegraphics[width=\textwidth]{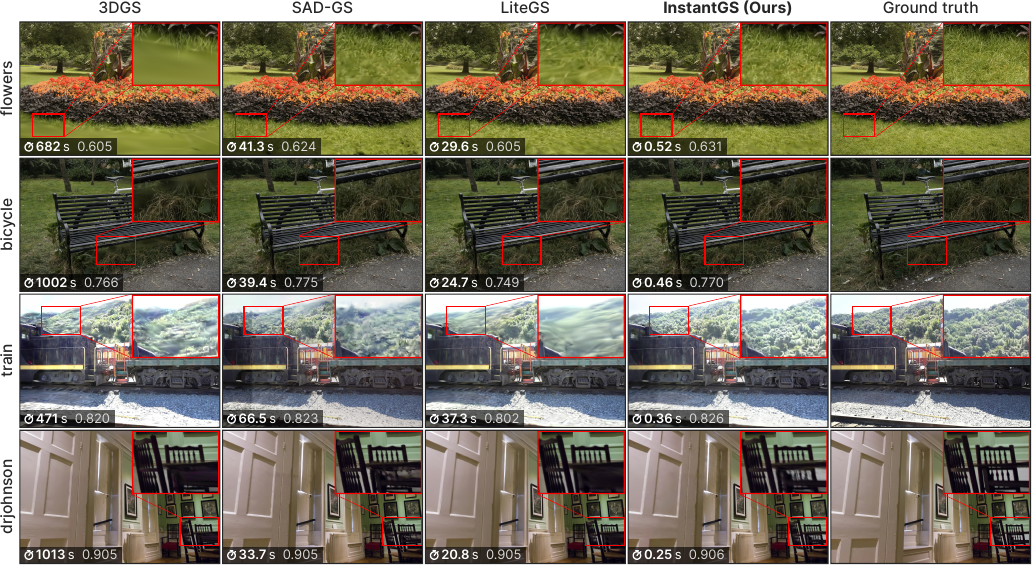}
  \caption{\textbf{Qualitative results.} The scenes are from the Mip-NeRF360, Tanks\&Temples, and Deep Blending datasets. Each rendering shows the training time and SSIM of its scene.}
  \label{fig:qualitative}
\end{figure*}

\begin{table*}[t]
  \caption{\textbf{Contribution of each component.} Each row adds the next component to the row above (\crefrange{sec:method:adopted}{sec:method:sys} and~\ref{sec:method:training}). Time is reported in seconds, and N is the number of Gaussians.}
  \label{tab:ladder}
  \centering

  \footnotesize

  \def\ladderbody{%
  \begin{tabular}{@{}l cccccc@{\hskip\dimexpr2\tabcolsep+\GroupGap\relax} cccccc@{\hskip\dimexpr2\tabcolsep+\GroupGap\relax} cccccc}
  \toprule
  \textbf{Dataset}
  & \GroupHead{f}{6}{\textbf{Mip-NeRF360}}
  & \GroupHead{m}{6}{\textbf{Tanks\&Temples}}
  & \GroupHead{l}{6}{\textbf{Deep Blending}} \\
  \cmidrule(l{\GroupL f}r{\GroupR f}){2-7} \cmidrule(l{\GroupL m}r{\GroupR m}){8-13} \cmidrule(l{\GroupL l}r{\GroupR l}){14-19}
  \textbf{Method}   %
  & \HdAuto*{Time\Down}{00.0} & \HdAuto{PSNR\Up}{00.00} & \HdAuto{SSIM\Up}{0.000} & \HdAuto{LPIPS\Down}{0.000} & \HdAuto{FPS\Up}{0000} & \HdAuto{N\Down}{0.0M}
  & \HdAuto*{Time\Down}{00.0} & \HdAuto{PSNR\Up}{00.00} & \HdAuto{SSIM\Up}{0.000} & \HdAuto{LPIPS\Down}{0.000} & \HdAuto{FPS\Up}{0000} & \HdAuto{N\Down}{0.0M}
  & \HdAuto*{Time\Down}{00.0} & \HdAuto{PSNR\Up}{00.00} & \HdAuto{SSIM\Up}{0.000} & \HdAuto{LPIPS\Down}{0.000} & \HdAuto{FPS\Up}{0000} & \HdAuto{N\Down}{0.0M} \\
  \midrule
  SAD-GS~\cite{Lyu2026SADGS} & 40.8 & 27.21 & 0.820 & 0.197 & 322 & 3.5M & 69.8 & 23.54 & 0.857 & 0.147 & 255 & 2.6M & 31.4 & 29.89 & 0.908 & 0.236 & 568 & 1.8M \\
  Base pipeline & 26.2 & 27.23 & 0.824 & 0.200 & 516 & 2.5M & 56.0 & 23.67 & 0.861 & 0.147 & 416 & 2.0M & 23.0 & 30.02 & 0.908 & 0.242 & 746 & 1.5M \\
  + Density control & 21.3 & 27.32 & 0.823 & 0.208 & 625 & 1.8M & 44.1 & 23.81 & 0.861 & 0.155 & 507 & 1.5M & 20.0 & 30.12 & 0.909 & 0.241 & 831 & 1.1M \\
  + Overhead reduction & 11.1 & 27.32 & 0.823 & 0.208 & 1939 & 1.8M & 28.5 & 23.83 & 0.862 & 0.154 & 1042 & 1.5M & 7.61 & 30.16 & 0.910 & 0.241 & 3491 & 1.1M \\
  + Storage and updates & 7.05 & 27.31 & 0.822 & 0.208 & 2188 & 1.8M & 20.0 & 23.74 & 0.860 & 0.156 & 1144 & 1.5M & 5.61 & 30.14 & 0.910 & 0.241 & 3682 & 1.1M \\
  + Rasterization and loss & 1.36 & 27.31 & 0.821 & 0.213 & 8482 & 1.7M & 2.70 & 23.81 & 0.857 & 0.162 & 5336 & 1.6M & 0.84 & 30.02 & 0.908 & 0.248 & 14824 & 1.1M \\
  + Recipe (=\textbf{InstantGS}) & 0.45 & 27.33 & 0.822 & 0.217 & 10105 & 1.5M & 0.38 & 23.60 & 0.858 & 0.171 & 9885 & 0.8M & 0.22 & 30.20 & 0.910 & 0.252 & 15863 & 0.8M \\
  \bottomrule
  \end{tabular}%
  }%
  \HdTable{\ladderbody}{\textwidth}{37}
\end{table*}

\subsection{Experimental Setup}

We implement InstantGS in PyTorch with custom CUDA kernels. All experiments are conducted on a single NVIDIA RTX 5090 GPU. 

\paragraph{Datasets and metrics.}
Following 3DGS~\cite{Kerbl2023GaussianSplatting}, we evaluate on nine scenes from Mip-NeRF360~\cite{Barron2022MipNeRF360}, two from Tanks\&Temples~\cite{Knapitsch2017Tanks}, and two from Deep Blending~\cite{Hedman2018DeepBlending}, holding out every eighth image for testing. For Mip-NeRF360, we use the pre-downscaled images released with the dataset ($4\times$ for outdoor and $2\times$ for indoor scenes). We report PSNR, SSIM~\cite{Wang2004SSIM}, LPIPS~\cite{Zhang2018LPIPS}, training time in seconds, rendering speed (FPS), and the number of Gaussians.

\paragraph{Baselines.}
We compare InstantGS with 3DGS~\cite{Kerbl2023GaussianSplatting} and recent acceleration methods Faster-GS~\cite{Hahlbohm2026FasterGS}, DashGaussian~\cite{Chen2025DashGaussian}, Taming-3DGS~\cite{Mallick2024Taming3DGS}, ShorterSplatting~\cite{Liu2026ShorterSplatting}, FastGS~\cite{Ren2026FastGS}, SAD-GS~\cite{Lyu2026SADGS}, and LiteGS~\cite{Liao2026LiteGS}, covering both fast and high-quality settings. All baselines are reproduced with the authors' official implementations, and every method is trained and evaluated under the same protocol. Following SAD-GS, the training times exclude structure-tensor map precomputation (Sec.~\ref{sec:method:alg}) for both SAD-GS and InstantGS. Our fused implementation (Sec.~\ref{sec:method:sys:training}) reduces the time required for this step from 0.55 seconds to 0.004 seconds per scene.

\paragraph{Training recipe.}
\label{sec:method:training}
Following SAD-GS~\cite{Lyu2026SADGS}, we combine the $\mathcal{L}_1$ and D-SSIM terms of 3DGS~\cite{Kerbl2023GaussianSplatting} with an additional $\mathcal{L}_2$ term to accelerate convergence:
\begin{equation}
\label{eq:loss}
\mathcal{L} = (1-\lambda)\,\mathcal{L}_1 + \lambda\,\mathcal{L}_{\text{D-SSIM}} + \lambda_2\,\mathcal{L}_2.
\end{equation}
The redesigned pipeline changes the cost of processing training views, so the base pipeline's training configuration does not fully exploit its efficiency. In particular, our multi-view rasterizer (Sec.~\ref{sec:method:sys:raster}) lowers the processing cost per view as batch size grows, allowing larger batches and substantially fewer optimization iterations. We adjust the remaining hyperparameters to this schedule to minimize training time at comparable rendering quality. Additionally, we use the same configuration across datasets except for the D-SSIM weight $\lambda$. The supplementary material lists the hyperparameters.

\subsection{Quantitative Results}
\Cref{tab:quant_main} compares training efficiency and rendering quality on three standard benchmarks. InstantGS achieves average training times below one second on all three datasets. 
The speedup is 66--92$\times$ over LiteGS, the fastest baseline, and 1300--4000$\times$ over 3DGS. In the top half of Tab.~\ref{tab:quant_main}, InstantGS also achieves the best SSIM on all three datasets. Its PSNR is the best on Deep Blending but lower on Mip-NeRF360 and Tanks\&Temples, mainly because the Gaussian positions do not fully converge with fewer iterations~\cite{Lyu2026SADGS}. InstantGS also renders the fastest on all three datasets, since rendering uses our accelerated rasterization.

To show that our speed advantage does not depend on sacrificing quality, we also report InstantGS (Quality), a variant tuned for the highest rendering quality rather than speed. It achieves the best PSNR, SSIM, and LPIPS on all three datasets while still training faster than every baseline.

\subsection{Qualitative Results}
\Cref{fig:qualitative} presents qualitative comparisons of InstantGS with 3DGS, SAD-GS, and LiteGS. Despite substantially shorter training times, InstantGS preserves fine scene details, including grass textures in the flowers and bicycle scenes that appear blurred in 3DGS and LiteGS. It also resolves the hillside trees in the train scene and the table and chairs in the drjohnson scene more clearly than the compared methods. We refer readers to the supplementary material and video for additional qualitative results.

\subsection{Ablation Study}
\label{sec:exp:ablation}

\paragraph{Contribution of each component.}
We start from SAD-GS~\cite{Lyu2026SADGS} and add the components of \crefrange{sec:method:adopted}{sec:method:sys} and~\ref{sec:method:training} one at a time (Tab.~\ref{tab:ladder}).
Each row is implemented separately, without the techniques of later subsections.
To isolate the contributions of \crefrange{sec:method:adopted}{sec:method:sys}, the corresponding rows retain the base pipeline's training configuration except for the changes explicitly introduced by each component.
The base pipeline (Sec.~\ref{sec:method:adopted}) reduces the training time by 20--36\% at comparable rendering quality.
Evidence-guided density control (Sec.~\ref{sec:method:alg}) then reduces the number of Gaussians by 26--30\% and the training time by 13--21\%, with little change in PSNR and SSIM.
This is because selective child creation adds children only in under-reconstructed regions, and optimizer-guided pruning removes only the Gaussians with the smallest loss increase.
LPIPS increases slightly on Mip-NeRF360 and Tanks\&Temples, since fewer Gaussians represent less high-frequency detail.
The systems optimizations (Sec.~\ref{sec:method:sys}) each further reduce the training time on all three datasets, and the speedup over SAD-GS reaches 26--37$\times$ while the rendering quality remains nearly unchanged.
Finally, the training recipe (Sec.~\ref{sec:method:training}) uses larger batches and far fewer iterations, raising the overall speedup to 92--184$\times$, with PSNR and SSIM on par with SAD-GS and slightly higher LPIPS.

\begin{table}[t]
  \centering
  \caption{\textbf{GPU profile on Mip-NeRF360.} Total GPU idle time, memory traffic, and executed instructions over the entire training for each row of Tab.~\ref{tab:ladder}.}
  \label{tab:runtime}

  \footnotesize

  \def\runtimebody{%
  \begin{tabular}{@{}l@{\hskip 2.5em}ccc}
  \toprule
  \textbf{Method}
  & \HdAuto*{Idle\Down}{0000\,ms} & \HdAuto{Memory traffic\Down}{\phantom{Memory traffic\Down}}
  & \HdAuto{Instructions\Down}{\phantom{Instructions\Down}} \\
  \midrule
  SAD-GS~\cite{Lyu2026SADGS} & 2875\,ms & 34.93\,TB & 15.41T \\
  Base pipeline & 2894\,ms & 22.40\,TB & \hphantom{0}6.54T \\
  + Density control & 2757\,ms & 15.95\,TB & \hphantom{0}5.57T \\
  + Overhead reduction & \hphantom{0}414\,ms & \hphantom{0}7.79\,TB & \hphantom{0}3.98T \\
  + Storage and updates & \hphantom{0}279\,ms & \hphantom{0}3.47\,TB & \hphantom{0}3.64T \\
  + Rasterization and loss & \hphantom{00}16\,ms & \hphantom{0}1.23\,TB & \hphantom{0}1.12T \\
  + Recipe (=\textbf{InstantGS}) & \hphantom{000}6\,ms & \hphantom{0}0.35\,TB & \hphantom{0}0.42T \\
  \bottomrule
  \end{tabular}%
  }%
  \HdTable{\runtimebody}{\columnwidth}{5}
\end{table}

\paragraph{GPU profile.}
To explain these speedups, we profile each row with NVIDIA Nsight Systems and Nsight Compute (Tab.~\ref{tab:runtime}).
Memory traffic is the number of bytes transferred between the L2 cache and GPU memory, and executed instructions are counted once per warp.
The base pipeline accelerates the kernels and reduces the instructions by more than half, but the GPU idle time between kernels remains nearly unchanged.
Evidence-guided density control then lowers the memory traffic and instructions by keeping fewer Gaussians.
Reducing the training overhead removes most of the idle time and lowers the memory traffic and instructions.
The rest of the idle time comes from operations that later subsections remove, such as memory reallocation (Sec.~\ref{sec:method:sys:storage}) and the synchronization for the Gaussian--tile pairs (Sec.~\ref{sec:method:sys:raster}).
Our Gaussian storage and parameter updates reduce the memory traffic.
The rasterization and loss changes remove the remaining idle time and further reduce the memory traffic and instructions.
Finally, the training recipe lowers the memory traffic and instructions by running fewer iterations.

\subsection{Online Reconstruction}

\label{sec:exp:online}

Online reconstruction optimizes scenes during capture to provide immediate feedback. The time available between keyframes constrains refinement, making training efficiency critical to reconstruction quality. We integrate InstantGS's systems optimizations into i3DGS~\cite{Meuleman2026i3DGS} without modifying its reconstruction algorithm, which estimates camera poses and updates the Gaussian representation online. Following i3DGS, we evaluate on three ordered sequences from Mip-NeRF360: garden, counter, and bonsai.

\begin{table}[t]
  \centering
  \caption{\textbf{Quantitative results of online reconstruction.} Iter.\ is the number of iterations per keyframe. Latency is the processing time per keyframe, and Time is the total processing time. As an offline reference, i3DGS + 20 epochs fine-tunes for 20 more iterations per keyframe after capture ends. The best results are in bold.}
  \label{tab:online}

  \footnotesize

  \def\onlinebody{%
  \begin{tabular}{@{}l cccccc}
  \toprule
  \textbf{Method}
  & \HdAuto*{Iter.}{000} & \HdAuto{Latency\Down}{000\,ms} & \HdAuto{Time\Down}{00.0\,s} & \HdAuto{PSNR\Up}{00.00} & \HdAuto{SSIM\Up}{0.000} & \HdAuto{LPIPS\Down}{0.000} \\
  \midrule
  i3DGS~\cite{Meuleman2026i3DGS} & 30 & 230\,ms & 55.0\,s & 26.74 & 0.838 & 0.222 \\
  i3DGS + \textbf{InstantGS} & 30 & \textbf{\hphantom{0}22\,ms} & \textbf{\hphantom{0}5.2\,s} & 26.63 & 0.833 & 0.225 \\
  i3DGS + \textbf{InstantGS} & 700 & 219\,ms & 52.3\,s & \textbf{27.69} & \textbf{0.854} & \textbf{0.184} \\
  \midrule
  i3DGS + 20 epochs & 30 & -- & 84.6\,s & 27.36 & 0.847 & 0.196 \\
  \bottomrule
  \end{tabular}%
  }%
  \HdTable{\onlinebody}{\columnwidth}{13}
\end{table}

\begin{figure}[t]
  \centering
  \includegraphics[width=\columnwidth]{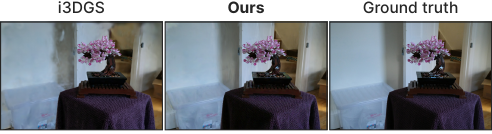}
  \caption{\textbf{Qualitative results of online reconstruction on the bonsai scene.} Ours (i3DGS + InstantGS) runs 700 iterations per keyframe, matching the latency of i3DGS (Tab.~\ref{tab:online}).}
  \label{fig:online}
\end{figure}

With 30 iterations per keyframe, InstantGS reduces processing latency from 230\,ms to 22\,ms, achieving an approximately 10$\times$ speedup at comparable rendering quality (see Tab.~\ref{tab:online}). This efficiency can also improve reconstruction within the original latency budget. InstantGS runs 700 iterations per keyframe in 219\,ms, compared with 30 iterations in 230\,ms for i3DGS. This additional refinement improves PSNR by 0.95\,dB and yields higher SSIM and lower LPIPS.

Note that the reconstruction obtained during capture also surpasses i3DGS with 20 additional epochs of offline refinement after capture. InstantGS achieves 27.69\,dB PSNR compared with 27.36\,dB for the refined baseline, with better SSIM and LPIPS, while requiring less total processing time: 52.3\,s versus 84.6\,s.

\Cref{fig:online} compares online reconstructions of the bonsai scene at comparable processing latency. InstantGS reduces the patchy artifacts visible on the background wall in i3DGS and better preserves details in the flowering bonsai and the texture of the tablecloth, producing an appearance closer to the ground truth.
The supplementary video demonstrates live reconstruction during scene capture with a phone.

\subsection{Streaming 4D Reconstruction}
\label{sec:exp:streaming}

Streaming 4D reconstruction recovers a dynamic scene from a continuous stream of images. For live streaming, each frame must be reconstructed before the next one arrives, making fast training essential. We apply InstantGS to MoRGS-s, the lightweight variant of MoRGS~\cite{Lee2026MoRGS}, following its experimental setup on N3DV~\cite{Li2022N3DV}, whose videos are captured at 30 FPS. \Cref{tab:streaming} shows that InstantGS reduces the per-frame reconstruction time from 2755\,ms to 20\,ms, achieving an approximately 136$\times$ speedup while maintaining comparable rendering quality. This reduction brings the per-frame time below the 33\,ms frame interval of the input videos, enabling real-time streaming 4D reconstruction. InstantGS also increases the rendering speed from 633\,FPS to 10460\,FPS. We refer readers to the supplementary video for a side-by-side comparison of MoRGS-s with and without InstantGS.

\begin{table}[t]
  \centering
  \caption{\textbf{Quantitative results of streaming 4D reconstruction on N3DV.} Time/frame is the average reconstruction time per frame, including the initial frame. FPS is the rendering speed.}
  \label{tab:streaming}

  \footnotesize

  \def\streamingbody{%
  \begin{tabular}{@{}l ccccc}
  \toprule
  \textbf{Method}
  & \HdAuto*{Time/frame\Down}{\phantom{Time/frame\Down}} & \HdAuto{PSNR\Up}{00.00} & \HdAuto{SSIM\Up}{0.000} & \HdAuto{LPIPS\Down}{0.000} & \HdAuto{FPS\Up}{0000} \\
  \midrule
  MoRGS-s~\cite{Lee2026MoRGS} & 2755\,ms & 32.64 & 0.954 & 0.115 & 633 \\
  MoRGS-s + \textbf{InstantGS} & \hphantom{00}20\,ms & 32.57 & 0.953 & 0.121 & 10460 \\
  \bottomrule
  \end{tabular}%
  }%
  \HdTable{\streamingbody}{\columnwidth}{11}
\end{table}

\section{Conclusion}
\label{sec:conclusion}

We present InstantGS, a system that trains 3D Gaussian Splatting scenes in under a second on average without requiring pretrained reconstruction models. Its design combines evidence-guided density control with coordinated systems optimizations, reducing both the Gaussian workload and the cost of processing it. Across standard benchmarks, these improvements deliver thousands of times faster training than the original 3DGS and tens of times faster training than recent acceleration methods, while maintaining comparable rendering quality.
Our optimizations also provide faster feedback in online reconstruction of static scenes and achieve real-time streaming 4D reconstruction of dynamic scenes.

\paragraph{Limitations and future work.} Our fastest configuration still exhibits quality trade-offs on some benchmarks. Future work could address this through adaptive optimization budgets that allocate additional refinement to difficult views and regions while maintaining low latency. Our evaluation is also limited to a single GPU platform. Exploring kernel configurations and precision policies across different GPU architectures would help assess portability and extend the benefits of the proposed design to a broader range of devices.

\section*{LLM Usage Statement}
We used Claude Code and Codex for writing assistance, literature search, coding, and experiments.
We directed these tools, verified all outputs, and take full responsibility for the content of this paper.

\par %
{
    \small
    \bibliographystyle{ieeenat_fullname}
    \bibliography{main}
}

\clearpage
\appendix
\crefname{table}{Table}{Tables}
\crefname{figure}{Figure}{Figures}
\crefname{section}{Section}{Sections}
\crefname{appendix}{Section}{Sections}
\Crefname{appendix}{Section}{Sections}
\setcounter{dbltopnumber}{4}
\renewcommand{\dbltopfraction}{0.95}
\edef\ArxivSupplPage{\the\value{page}}
\let\ArxivMakeTitleSuppl\maketitlesupplementary
\def\maketitlesupplementary{\setcounter{page}{\ArxivSupplPage}\ArxivMakeTitleSuppl}
\setcounter{page}{1}
\maketitlesupplementary
\section{Hyperparameters}
\label{sec:suppl_hyper}
\begin{center}
\let\TabStrutHook\TabStrut %
\captionsetup{position=top}%
\captionof{table}{\textbf{Hyperparameters.}}
\label{tab:suppl_hyper}
\footnotesize
\newlength{\HyperNameW}\newlength{\HyperValW}%
\settowidth{\HyperValW}{8\,$\rightarrow$\,4\,$\rightarrow$\,2\,$\rightarrow$\,1 (at 400, 500, 750)}%
\setlength{\HyperNameW}{\dimexpr\columnwidth-\HyperValW\relax}%
\def\hyperbody{%
\begin{tabular}{@{}w{l}{\HyperNameW}@{}w{c}{\HyperValW}@{}}
\toprule
\textbf{Parameter} & \textbf{InstantGS} \\
\midrule
Iterations & 1000 \\
Batch size & 4\,$\rightarrow$\,2 (at 800) \\
Image downsampling factor & 4\,$\rightarrow$\,2\,$\rightarrow$\,1 (at 400, 600) \\
SH degree increase & 150, 350, 550 \\
\midrule
Final position learning rate & $5{\times}10^{-6}$ \\
SH rest learning rate & $6.5{\times}10^{-4}$ \\
Initial scale learning rate & $4{\times}10^{-2}$ \\
Final scale learning rate & $10^{-2}$ \\
Initial rotation learning rate & $4{\times}10^{-3}$ \\
Final rotation learning rate & $2{\times}10^{-3}$ \\
Adam $\beta_1$ & 0.6 \\
Adam $\beta_2$ & 0.9985 \\
\midrule
D-SSIM weight $\lambda$ & 0.65 (M360, DB) / 1.0 (T\&T) \\
SSIM window size & $3{\times}3$ \\
$\mathcal{L}_2$ weight $\lambda_2$ & 6 \\
Scale regularization weight & $10^{-7}$ \\
Opacity entropy weight & 0.03 \\
\midrule
Densification from & 60 \\
Densification until & 700 \\
AbsGS~\cite{Ye2024AbsGS} densification interval & 40 \\
AbsGS gradient threshold & $5{\times}10^{-4}$ \\
SAD-GS~\cite{Lyu2026SADGS} densification interval & 200 \\
Frequency statistics interval & 20 \\
Frequency statistics opacity threshold & 0.4 \\
Frequency statistics transmittance threshold & 0.9 \\
Frequency violation threshold & 0.75 \\
Multiview consistency threshold & 0.8 \\
\midrule
Initial opacity & 0.2 \\
Opacity pruning threshold & 0.05 \\
Opacity reset interval & 200 \\
Opacity reset factor & 0.9 \\
\midrule
Child creation consistency threshold & 0.6 \\
Child creation error threshold & 0.7 \\
Optimizer-guided pruning fraction & 0.25 \\
\bottomrule
\end{tabular}%
}%
\def\qhyperbody{%
\begin{tabular}{@{}w{l}{\HyperNameW}@{}w{c}{\HyperValW}@{}}
\toprule
\textbf{Parameter} & \textbf{InstantGS (Quality)} \\
\midrule
Iterations & 1600 \\
Batch size & 8\,$\rightarrow$\,2 (at 900) \\
Image downsampling factor & 8\,$\rightarrow$\,4\,$\rightarrow$\,2\,$\rightarrow$\,1 (at 400, 500, 750) \\
SH degree increase & 50, 150, 300 \\
Final position learning rate & $10^{-6}$ \\
Initial scale learning rate & $2{\times}10^{-2}$ \\
Final scale learning rate & $5{\times}10^{-3}$ \\
$\mathcal{L}_2$ weight $\lambda_2$ & 50 (M360) / 15 (T\&T, DB) \\
Opacity entropy weight & $10^{-3}$ \\
Densification until & 900 \\
SAD-GS densification interval & 100 \\
Opacity pruning threshold & 0.01 \\
Opacity reset interval & 100 \\
Optimizer-guided pruning fraction & 0.1 \\
\bottomrule
\end{tabular}%
}%
\hyperbody\par\nointerlineskip\vspace{6pt plus 1fill}%
\qhyperbody\par\vskip 0pt\penalty-10000%
\end{center}

\noindent\Cref{tab:suppl_hyper} lists the hyperparameters of InstantGS that differ from SAD-GS~\cite{Lyu2026SADGS}, and those of InstantGS (Quality) that differ from InstantGS.

\section{Additional Ablations}
\label{sec:suppl_recipe}

\paragraph{Pruning score.} We compare the score of our optimizer-guided pruning with the sensitivity score of Speedy-Splat~\cite{Hanson2025SpeedySplat}, which requires additional rendering, and with opacity as a simple reference. With each score, we remove the 25\% of the Gaussians with the smallest scores at each pruning step. \Cref{fig:suppl_prune} (left) shows that, at the first pruning step, our score increases the training loss about as much as the Speedy-Splat score and far less than opacity. The loss also increases without pruning because densification runs at the same iteration. In the final results (right), our score is comparable to the Speedy-Splat score in PSNR and the number of Gaussians while slightly shortening the training time. Both scores are implemented in our optimized pipeline.

\par\addvspace{\intextsep}%
\begin{center}
  \begin{minipage}[c]{0.393\columnwidth}
    \includegraphics[width=\linewidth]{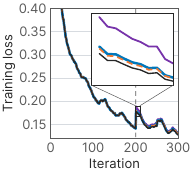}
  \end{minipage}\hfill
  \begin{minipage}[c]{0.587\columnwidth}\raggedleft
    \let\TabStrutHook\TabStrut %
    \footnotesize
    \def\prunebody{%
    \begin{tabular}{@{}l ccc}
    \toprule
    \textbf{Pruning score}
    & \HdAuto*{Time\Down}{0.00} & \HdAuto{PSNR\Up}{00.00} & \HdAuto{N\Down}{0.00M} \\
    \midrule
    \raisebox{0.25ex}{\includegraphics[height=0.3em]{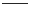}}\,No pruning & 0.53 & 27.35 & 1.90M \\
    \raisebox{0.25ex}{\includegraphics[height=0.3em]{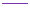}}\,Opacity & 0.46 & 27.19 & 1.54M \\
    \raisebox{0.25ex}{\includegraphics[height=0.3em]{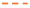}}\,Speedy-Splat & 0.51 & 27.32 & 1.50M \\
    \raisebox{0.25ex}{\includegraphics[height=0.3em]{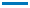}}\,\textbf{Ours} & 0.45 & 27.33 & 1.48M \\
    \bottomrule
    \end{tabular}%
    }%
    \raisebox{2.26mm}[\height][\depth]{\HdTable{\prunebody}{\linewidth}{7}}%
  \end{minipage}
  \captionof{figure}{\textbf{Pruning score comparison.} Training loss (left) and final results (right), averaged over the Mip-NeRF360 scenes. Time is reported in seconds, and N is the number of Gaussians.}
  \label{fig:suppl_prune}
\end{center}
\addvspace{\intextsep}%

\paragraph{Training recipe.} \Cref{tab:suppl_recipe} reports the results of SAD-GS~\cite{Lyu2026SADGS} on Mip-NeRF360 trained with the applicable settings of the InstantGS training recipe. The recipe shortens the training time of SAD-GS, but SAD-GS remains far slower than InstantGS.

\par\addvspace{\intextsep}%
\begin{center}
  \let\TabStrutHook\TabStrut %
  \captionsetup{position=top}%
  \captionof{table}{\textbf{Training recipe ablation on Mip-NeRF360.} Time is reported in seconds, and N is the number of Gaussians.}
  \label{tab:suppl_recipe}
  \footnotesize
  \def\recipebody{%
  \begin{tabular}{@{}l cccccc}
  \toprule
  \textbf{Method}
  & \HdAuto*{Time\Down}{00.0} & \HdAuto{PSNR\Up}{00.00} & \HdAuto{SSIM\Up}{0.000} & \HdAuto{LPIPS\Down}{0.000} & \HdAuto{FPS\Up}{0000} & \HdAuto{N\Down}{0.0M} \\
  \midrule
  SAD-GS~\cite{Lyu2026SADGS} & 40.8 & 27.21 & 0.820 & 0.197 & 322 & 3.5M \\
  SAD-GS w/ recipe & 37.1 & 26.98 & 0.818 & 0.195 & 221 & 4.9M \\
  \textbf{InstantGS} & 0.45 & 27.33 & 0.822 & 0.217 & 10105 & 1.5M \\
  \bottomrule
  \end{tabular}%
  }%
  \HdTable{\recipebody}{\columnwidth}{13}%
\end{center}
\addvspace{\intextsep}%

\section{Additional Results}
\label{sec:suppl_per_scene}
\label{sec:suppl_qualitative}

\begin{figure*}[t]
  \centering
  \includegraphics[width=\textwidth]{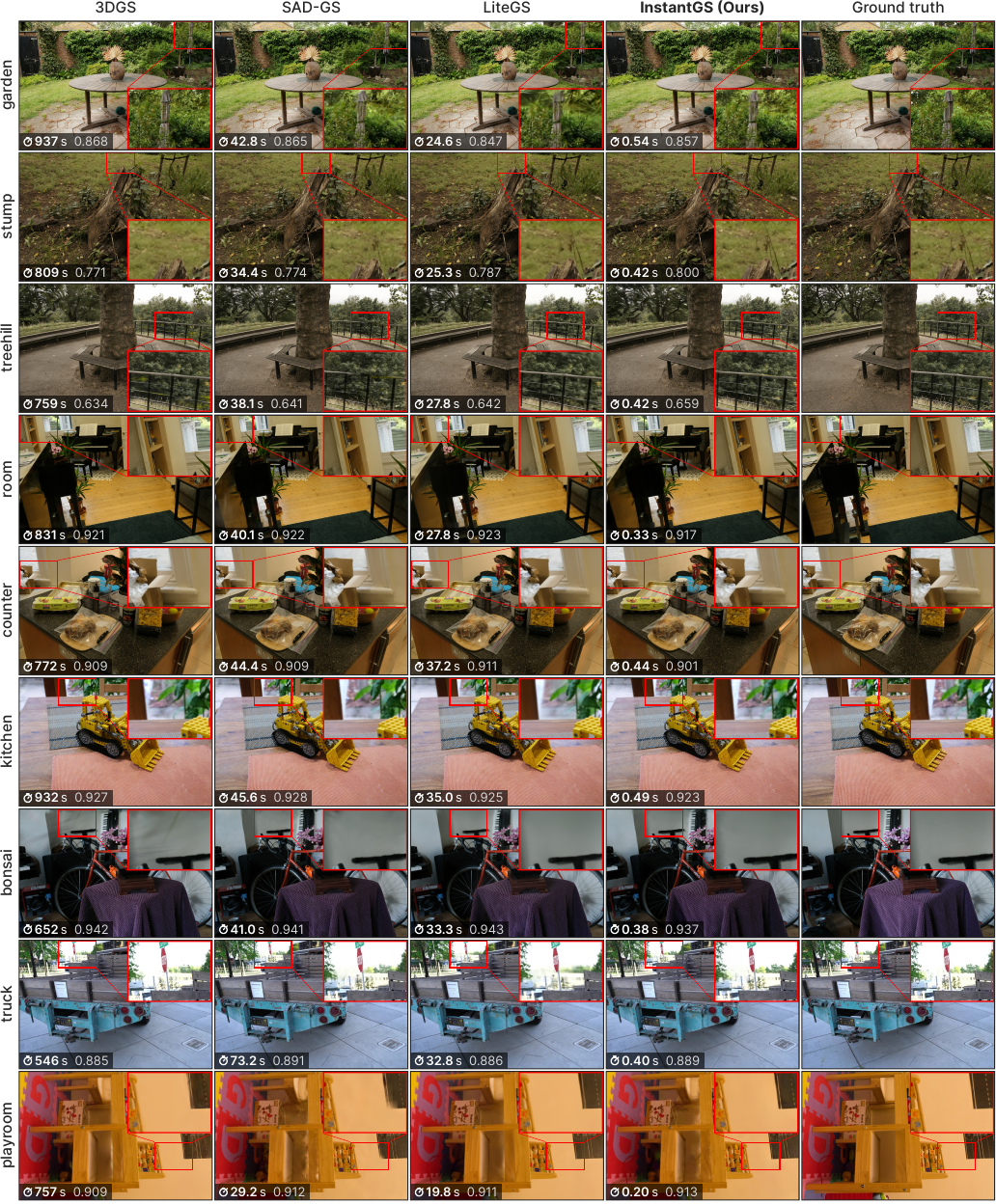}
  \caption{\textbf{Additional qualitative results.} The scenes are from the Mip-NeRF360, Tanks\&Temples, and Deep Blending datasets. Each rendering shows the training time and SSIM of its scene.}
  \label{fig:suppl_qualitative}
\end{figure*}

\Crefrange{tab:suppl_time}{tab:suppl_gaussians} list the per-scene results of Tab.~1 of the paper, and \cref{fig:suppl_qualitative} shows the nine scenes not shown in the paper.

\begin{table*}[t]
  \caption{\textbf{Per-scene training time.} Time is reported in seconds.}
  \label{tab:suppl_time}
  \centering

  \footnotesize

  \def\timebody{%
  \SceneWidths
  \begin{tabular}{@{}l *{9}{w{c}{\ColMN}}@{\hskip\dimexpr2\tabcolsep+\GroupGap\relax} *{2}{w{c}{\ColTT}}@{\hskip\dimexpr2\tabcolsep+\GroupGap\relax} *{2}{w{c}{\ColDB}}}
  \toprule
  \textbf{Dataset}
  & \GroupHead{f}{9}{\textbf{Mip-NeRF360}}
  & \GroupHead{m}{2}{\textbf{Tanks\&Temples}}
  & \GroupHead{l}{2}{\textbf{Deep Blending}} \\
  \cmidrule(l{\GroupL f}r{\GroupR f}){2-10} \cmidrule(l{\GroupL m}r{\GroupR m}){11-12} \cmidrule(l{\GroupL l}r{\GroupR l}){13-14}
  \textbf{Method}
  & bicycle & flowers & garden & stump & treehill & room & counter & kitchen & bonsai
  & truck & train
  & drjohnson & playroom \\
  \CMidrule
  DashGaussian~\cite{Chen2025DashGaussian} & 218 & 161 & 194 & 136 & 181 & 127 & 130 & 184 & 123 & 123 & 142 & 121 & 94.1 \\
  Taming-3DGS~\cite{Mallick2024Taming3DGS} & 134 & 114 & 214 & 99.7 & 129 & 131 & 150 & 172 & 142 & 88.9 & 102 & 106 & 90.8 \\
  ShorterSplatting~\cite{Liu2026ShorterSplatting} & 114 & 107 & 133 & 89.9 & 101 & 87.4 & 86.5 & 103 & 84.0 & 104 & 107 & 87.0 & 79.8 \\
  FastGS~\cite{Ren2026FastGS} & 70.4 & 74.4 & 91.0 & 63.4 & 67.0 & 75.6 & 83.7 & 105 & 83.4 & 64.2 & 68.3 & 65.9 & 60.4 \\
  SAD-GS~\cite{Lyu2026SADGS} & 39.4 & 41.3 & 42.8 & 34.4 & 38.1 & 40.1 & 44.4 & 45.6 & 41.0 & 73.2 & 66.5 & 33.7 & 29.2 \\
  LiteGS~\cite{Liao2026LiteGS} & 24.7 & 29.6 & 24.6 & 25.3 & 27.8 & 27.8 & 37.2 & 35.0 & 33.3 & 32.8 & 37.3 & 20.8 & 19.8 \\
  \textbf{InstantGS} & 0.46 & 0.52 & 0.54 & 0.42 & 0.42 & 0.33 & 0.44 & 0.49 & 0.38 & 0.40 & 0.36 & 0.25 & 0.20 \\
  \CMidrule
  3DGS~\cite{Kerbl2023GaussianSplatting} & 1002 & 682 & 937 & 809 & 759 & 831 & 772 & 932 & 652 & 546 & 471 & 1013 & 757 \\
  Faster-GS~\cite{Hahlbohm2026FasterGS} & 244 & 159 & 241 & 201 & 169 & 119 & 118 & 159 & 106 & 132 & 97.1 & 170 & 121 \\
  Taming-3DGS (Big) & 553 & 361 & 509 & 402 & 371 & 281 & 269 & 319 & 235 & 273 & 179 & 330 & 264 \\
  FastGS (Big) & 121 & 114 & 210 & 98.1 & 100 & 104 & 112 & 207 & 136 & 97.9 & 91.3 & 92.5 & 87.4 \\
  LiteGS (Quality) & 106 & 91.3 & 108 & 74.5 & 71.6 & 80.3 & 89.1 & 112 & 94.9 & 74.4 & 84.4 & 64.0 & 56.2 \\
  \textbf{InstantGS (Quality)} & 2.14 & 2.42 & 2.19 & 1.83 & 2.08 & 1.23 & 1.71 & 1.84 & 1.38 & 1.47 & 1.22 & 0.89 & 0.69 \\
  \CBottomrule
  \end{tabular}%
  }%
  \setlength{\tabcolsep}{0pt}\sbox0{\timebody}%
  \setlength{\tabcolsep}{\dimexpr(\textwidth-\wd0)/27\relax}%
  \timebody
\end{table*}

\begin{table*}[t]
  \caption{\textbf{Per-scene PSNR.}}
  \label{tab:suppl_psnr}
  \centering

  \footnotesize

  \def\psnrbody{%
  \SceneWidths
  \begin{tabular}{@{}l *{9}{w{c}{\ColMN}}@{\hskip\dimexpr2\tabcolsep+\GroupGap\relax} *{2}{w{c}{\ColTT}}@{\hskip\dimexpr2\tabcolsep+\GroupGap\relax} *{2}{w{c}{\ColDB}}}
  \toprule
  \textbf{Dataset}
  & \GroupHead{f}{9}{\textbf{Mip-NeRF360}}
  & \GroupHead{m}{2}{\textbf{Tanks\&Temples}}
  & \GroupHead{l}{2}{\textbf{Deep Blending}} \\
  \cmidrule(l{\GroupL f}r{\GroupR f}){2-10} \cmidrule(l{\GroupL m}r{\GroupR m}){11-12} \cmidrule(l{\GroupL l}r{\GroupR l}){13-14}
  \textbf{Method}
  & bicycle & flowers & garden & stump & treehill & room & counter & kitchen & bonsai
  & truck & train
  & drjohnson & playroom \\
  \CMidrule
  DashGaussian~\cite{Chen2025DashGaussian} & 25.43 & 21.93 & 27.60 & 27.06 & 23.02 & 31.77 & 28.98 & 31.44 & 31.93 & 25.83 & 22.23 & 29.52 & 30.73 \\
  Taming-3DGS~\cite{Mallick2024Taming3DGS} & 24.84 & 21.08 & 27.44 & 26.15 & 23.06 & 31.32 & 28.63 & 31.05 & 31.82 & 25.25 & 22.29 & 29.51 & 30.11 \\
  ShorterSplatting~\cite{Liu2026ShorterSplatting} & 25.14 & 21.68 & 27.16 & 26.63 & 22.50 & 30.90 & 28.77 & 31.18 & 31.46 & 25.17 & 21.71 & 28.96 & 29.92 \\
  FastGS~\cite{Ren2026FastGS} & 24.83 & 21.36 & 27.24 & 26.52 & 22.89 & 31.73 & 29.09 & 31.74 & 32.22 & 25.78 & 22.45 & 29.49 & 30.45 \\
  SAD-GS~\cite{Lyu2026SADGS} & 25.14 & 21.59 & 27.13 & 26.41 & 22.58 & 31.20 & 28.63 & 30.72 & 31.44 & 25.42 & 21.65 & 29.38 & 30.39 \\
  LiteGS~\cite{Liao2026LiteGS} & 25.04 & 21.71 & 27.13 & 27.11 & 23.14 & 31.82 & 28.97 & 31.37 & 31.84 & 25.79 & 21.59 & 29.55 & 30.77 \\
  \textbf{InstantGS} & 25.24 & 21.98 & 27.12 & 27.13 & 23.31 & 31.05 & 28.49 & 30.90 & 30.72 & 25.40 & 21.80 & 29.59 & 30.81 \\
  \CMidrule
  3DGS~\cite{Kerbl2023GaussianSplatting} & 25.22 & 21.59 & 27.50 & 26.62 & 22.58 & 31.71 & 29.06 & 31.36 & 32.32 & 25.44 & 22.07 & 29.47 & 30.11 \\
  Faster-GS~\cite{Hahlbohm2026FasterGS} & 25.26 & 21.63 & 27.44 & 26.58 & 22.60 & 31.69 & 29.06 & 31.21 & 32.37 & 25.49 & 22.06 & 29.42 & 30.21 \\
  Taming-3DGS (Big) & 25.52 & 21.83 & 27.75 & 26.91 & 22.95 & 32.22 & 29.05 & 31.79 & 32.49 & 25.93 & 22.20 & 29.54 & 30.55 \\
  FastGS (Big) & 25.23 & 21.69 & 27.71 & 26.97 & 22.80 & 31.91 & 29.48 & 31.96 & 32.96 & 26.10 & 22.56 & 29.71 & 30.81 \\
  LiteGS (Quality) & 25.66 & 21.76 & 27.89 & 27.17 & 23.25 & 32.55 & 29.74 & 32.45 & 33.06 & 26.39 & 22.86 & 29.86 & 30.85 \\
  \textbf{InstantGS (Quality)} & 25.84 & 22.56 & 28.00 & 27.27 & 23.55 & 32.00 & 29.62 & 32.13 & 32.51 & 26.31 & 22.97 & 30.01 & 30.90 \\
  \CBottomrule
  \end{tabular}%
  }%
  \setlength{\tabcolsep}{0pt}\sbox0{\psnrbody}%
  \setlength{\tabcolsep}{\dimexpr(\textwidth-\wd0)/27\relax}%
  \psnrbody
\end{table*}

\begin{table*}[t]
  \caption{\textbf{Per-scene SSIM.}}
  \label{tab:suppl_ssim}
  \centering

  \footnotesize

  \def\ssimbody{%
  \SceneWidths
  \begin{tabular}{@{}l *{9}{w{c}{\ColMN}}@{\hskip\dimexpr2\tabcolsep+\GroupGap\relax} *{2}{w{c}{\ColTT}}@{\hskip\dimexpr2\tabcolsep+\GroupGap\relax} *{2}{w{c}{\ColDB}}}
  \toprule
  \textbf{Dataset}
  & \GroupHead{f}{9}{\textbf{Mip-NeRF360}}
  & \GroupHead{m}{2}{\textbf{Tanks\&Temples}}
  & \GroupHead{l}{2}{\textbf{Deep Blending}} \\
  \cmidrule(l{\GroupL f}r{\GroupR f}){2-10} \cmidrule(l{\GroupL m}r{\GroupR m}){11-12} \cmidrule(l{\GroupL l}r{\GroupR l}){13-14}
  \textbf{Method}
  & bicycle & flowers & garden & stump & treehill & room & counter & kitchen & bonsai
  & truck & train
  & drjohnson & playroom \\
  \CMidrule
  DashGaussian~\cite{Chen2025DashGaussian} & 0.771 & 0.617 & 0.864 & 0.785 & 0.639 & 0.915 & 0.903 & 0.921 & 0.938 & 0.885 & 0.816 & 0.905 & 0.910 \\
  Taming-3DGS~\cite{Mallick2024Taming3DGS} & 0.718 & 0.555 & 0.858 & 0.738 & 0.625 & 0.909 & 0.898 & 0.922 & 0.936 & 0.868 & 0.805 & 0.903 & 0.903 \\
  ShorterSplatting~\cite{Liu2026ShorterSplatting} & 0.763 & 0.612 & 0.860 & 0.769 & 0.625 & 0.916 & 0.902 & 0.926 & 0.935 & 0.878 & 0.815 & 0.894 & 0.901 \\
  FastGS~\cite{Ren2026FastGS} & 0.722 & 0.575 & 0.847 & 0.752 & 0.608 & 0.913 & 0.901 & 0.925 & 0.939 & 0.876 & 0.808 & 0.899 & 0.909 \\
  SAD-GS~\cite{Lyu2026SADGS} & 0.775 & 0.624 & 0.865 & 0.774 & 0.641 & 0.922 & 0.909 & 0.928 & 0.941 & 0.891 & 0.823 & 0.905 & 0.912 \\
  LiteGS~\cite{Liao2026LiteGS} & 0.749 & 0.605 & 0.847 & 0.787 & 0.642 & 0.923 & 0.911 & 0.925 & 0.943 & 0.886 & 0.802 & 0.905 & 0.911 \\
  \textbf{InstantGS} & 0.770 & 0.631 & 0.857 & 0.800 & 0.659 & 0.917 & 0.901 & 0.923 & 0.937 & 0.889 & 0.826 & 0.906 & 0.913 \\
  \CMidrule
  3DGS~\cite{Kerbl2023GaussianSplatting} & 0.766 & 0.605 & 0.868 & 0.771 & 0.634 & 0.921 & 0.909 & 0.927 & 0.942 & 0.885 & 0.820 & 0.905 & 0.909 \\
  Faster-GS~\cite{Hahlbohm2026FasterGS} & 0.769 & 0.608 & 0.868 & 0.772 & 0.636 & 0.921 & 0.909 & 0.929 & 0.942 & 0.885 & 0.823 & 0.905 & 0.909 \\
  Taming-3DGS (Big) & 0.779 & 0.612 & 0.873 & 0.783 & 0.647 & 0.924 & 0.910 & 0.931 & 0.944 & 0.892 & 0.818 & 0.908 & 0.910 \\
  FastGS (Big) & 0.761 & 0.615 & 0.872 & 0.784 & 0.628 & 0.923 & 0.911 & 0.934 & 0.949 & 0.889 & 0.824 & 0.907 & 0.915 \\
  LiteGS (Quality) & 0.787 & 0.625 & 0.874 & 0.794 & 0.649 & 0.929 & 0.917 & 0.935 & 0.949 & 0.893 & 0.830 & 0.909 & 0.912 \\
  \textbf{InstantGS (Quality)} & 0.791 & 0.656 & 0.872 & 0.807 & 0.670 & 0.924 & 0.909 & 0.930 & 0.942 & 0.900 & 0.849 & 0.912 & 0.916 \\
  \CBottomrule
  \end{tabular}%
  }%
  \setlength{\tabcolsep}{0pt}\sbox0{\ssimbody}%
  \setlength{\tabcolsep}{\dimexpr(\textwidth-\wd0)/27\relax}%
  \ssimbody
\end{table*}

\begin{table*}[t]
  \caption{\textbf{Per-scene LPIPS.}}
  \label{tab:suppl_lpips}
  \centering

  \footnotesize

  \def\lpipsbody{%
  \SceneWidths
  \begin{tabular}{@{}l *{9}{w{c}{\ColMN}}@{\hskip\dimexpr2\tabcolsep+\GroupGap\relax} *{2}{w{c}{\ColTT}}@{\hskip\dimexpr2\tabcolsep+\GroupGap\relax} *{2}{w{c}{\ColDB}}}
  \toprule
  \textbf{Dataset}
  & \GroupHead{f}{9}{\textbf{Mip-NeRF360}}
  & \GroupHead{m}{2}{\textbf{Tanks\&Temples}}
  & \GroupHead{l}{2}{\textbf{Deep Blending}} \\
  \cmidrule(l{\GroupL f}r{\GroupR f}){2-10} \cmidrule(l{\GroupL m}r{\GroupR m}){11-12} \cmidrule(l{\GroupL l}r{\GroupR l}){13-14}
  \textbf{Method}
  & bicycle & flowers & garden & stump & treehill & room & counter & kitchen & bonsai
  & truck & train
  & drjohnson & playroom \\
  \CMidrule
  DashGaussian~\cite{Chen2025DashGaussian} & 0.212 & 0.327 & 0.121 & 0.215 & 0.319 & 0.230 & 0.209 & 0.141 & 0.205 & 0.152 & 0.211 & 0.247 & 0.248 \\
  Taming-3DGS~\cite{Mallick2024Taming3DGS} & 0.294 & 0.407 & 0.126 & 0.291 & 0.385 & 0.249 & 0.222 & 0.141 & 0.221 & 0.183 & 0.238 & 0.266 & 0.276 \\
  ShorterSplatting~\cite{Liu2026ShorterSplatting} & 0.223 & 0.328 & 0.113 & 0.240 & 0.342 & 0.218 & 0.206 & 0.126 & 0.206 & 0.144 & 0.200 & 0.248 & 0.241 \\
  FastGS~\cite{Ren2026FastGS} & 0.296 & 0.389 & 0.157 & 0.281 & 0.416 & 0.239 & 0.219 & 0.136 & 0.213 & 0.177 & 0.241 & 0.272 & 0.262 \\
  SAD-GS~\cite{Lyu2026SADGS} & 0.193 & 0.287 & 0.104 & 0.203 & 0.283 & 0.202 & 0.187 & 0.125 & 0.191 & 0.112 & 0.181 & 0.241 & 0.232 \\
  LiteGS~\cite{Liao2026LiteGS} & 0.253 & 0.350 & 0.149 & 0.227 & 0.349 & 0.207 & 0.193 & 0.131 & 0.195 & 0.136 & 0.230 & 0.257 & 0.237 \\
  \textbf{InstantGS} & 0.231 & 0.312 & 0.131 & 0.207 & 0.314 & 0.216 & 0.206 & 0.132 & 0.201 & 0.138 & 0.204 & 0.256 & 0.247 \\
  \CMidrule
  3DGS~\cite{Kerbl2023GaussianSplatting} & 0.209 & 0.336 & 0.107 & 0.216 & 0.326 & 0.217 & 0.199 & 0.126 & 0.203 & 0.142 & 0.197 & 0.236 & 0.241 \\
  Faster-GS~\cite{Hahlbohm2026FasterGS} & 0.203 & 0.334 & 0.106 & 0.214 & 0.322 & 0.215 & 0.198 & 0.125 & 0.203 & 0.142 & 0.193 & 0.235 & 0.239 \\
  Taming-3DGS (Big) & 0.195 & 0.333 & 0.100 & 0.202 & 0.313 & 0.210 & 0.198 & 0.122 & 0.200 & 0.129 & 0.209 & 0.234 & 0.235 \\
  FastGS (Big) & 0.233 & 0.326 & 0.099 & 0.227 & 0.365 & 0.211 & 0.193 & 0.115 & 0.184 & 0.139 & 0.210 & 0.244 & 0.236 \\
  LiteGS (Quality) & 0.193 & 0.316 & 0.106 & 0.213 & 0.338 & 0.196 & 0.185 & 0.116 & 0.185 & 0.128 & 0.191 & 0.239 & 0.235 \\
  \textbf{InstantGS (Quality)} & 0.193 & 0.284 & 0.106 & 0.185 & 0.285 & 0.203 & 0.190 & 0.121 & 0.190 & 0.115 & 0.177 & 0.234 & 0.230 \\
  \CBottomrule
  \end{tabular}%
  }%
  \setlength{\tabcolsep}{0pt}\sbox0{\lpipsbody}%
  \setlength{\tabcolsep}{\dimexpr(\textwidth-\wd0)/27\relax}%
  \lpipsbody
\end{table*}

\begin{table*}[t]
  \caption{\textbf{Per-scene rendering speed (FPS).}}
  \label{tab:suppl_fps}
  \centering

  \footnotesize

  \def\fpsbody{%
  \SceneWidths
  \begin{tabular}{@{}l *{9}{w{c}{\ColMN}}@{\hskip\dimexpr2\tabcolsep+\GroupGap\relax} *{2}{w{c}{\ColTT}}@{\hskip\dimexpr2\tabcolsep+\GroupGap\relax} *{2}{w{c}{\ColDB}}}
  \toprule
  \textbf{Dataset}
  & \GroupHead{f}{9}{\textbf{Mip-NeRF360}}
  & \GroupHead{m}{2}{\textbf{Tanks\&Temples}}
  & \GroupHead{l}{2}{\textbf{Deep Blending}} \\
  \cmidrule(l{\GroupL f}r{\GroupR f}){2-10} \cmidrule(l{\GroupL m}r{\GroupR m}){11-12} \cmidrule(l{\GroupL l}r{\GroupR l}){13-14}
  \textbf{Method}
  & bicycle & flowers & garden & stump & treehill & room & counter & kitchen & bonsai
  & truck & train
  & drjohnson & playroom \\
  \CMidrule
  DashGaussian~\cite{Chen2025DashGaussian} & 217 & 348 & 309 & 380 & 306 & 273 & 291 & 228 & 347 & 418 & 334 & 264 & 384 \\
  Taming-3DGS~\cite{Mallick2024Taming3DGS} & 501 & 700 & 385 & 783 & 592 & 513 & 448 & 421 & 509 & 897 & 712 & 753 & 887 \\
  ShorterSplatting~\cite{Liu2026ShorterSplatting} & 602 & 603 & 405 & 748 & 708 & 431 & 533 & 452 & 626 & 508 & 559 & 586 & 693 \\
  FastGS~\cite{Ren2026FastGS} & 1714 & 1522 & 1476 & 1890 & 1861 & 1715 & 1529 & 1337 & 1612 & 1733 & 1408 & 1713 & 1913 \\
  SAD-GS~\cite{Lyu2026SADGS} & 231 & 226 & 259 & 274 & 259 & 435 & 377 & 402 & 431 & 260 & 249 & 522 & 613 \\
  LiteGS~\cite{Liao2026LiteGS} & 917 & 708 & 970 & 867 & 802 & 829 & 615 & 650 & 660 & 672 & 526 & 892 & 946 \\
  \textbf{InstantGS} & 9410 & 7627 & 8408 & 10038 & 10476 & 12778 & 10244 & 10044 & 11922 & 10010 & 9760 & 14623 & 17103 \\
  \CMidrule
  3DGS~\cite{Kerbl2023GaussianSplatting} & 114 & 230 & 151 & 175 & 198 & 259 & 271 & 222 & 375 & 251 & 284 & 169 & 275 \\
  Faster-GS~\cite{Hahlbohm2026FasterGS} & 854 & 1373 & 985 & 1311 & 1291 & 1379 & 1315 & 1121 & 1545 & 1215 & 1128 & 1258 & 1559 \\
  Taming-3DGS (Big) & 151 & 241 & 197 & 251 & 230 & 254 & 264 & 256 & 316 & 285 & 381 & 251 & 321 \\
  FastGS (Big) & 1151 & 1131 & 750 & 1425 & 1451 & 1466 & 1301 & 815 & 1123 & 1189 & 1098 & 1534 & 1616 \\
  LiteGS (Quality) & 592 & 692 & 442 & 894 & 977 & 853 & 770 & 649 & 712 & 890 & 756 & 882 & 1065 \\
  \textbf{InstantGS (Quality)} & 3949 & 3257 & 4024 & 4792 & 4516 & 8088 & 5628 & 5191 & 7811 & 4913 & 5056 & 9942 & 12046 \\
  \CBottomrule
  \end{tabular}%
  }%
  \setlength{\tabcolsep}{0pt}\sbox0{\fpsbody}%
  \setlength{\tabcolsep}{\dimexpr(\textwidth-\wd0)/27\relax}%
  \fpsbody
\end{table*}

\begin{table*}[t]
  \caption{\textbf{Per-scene number of Gaussians.}}
  \label{tab:suppl_gaussians}
  \centering

  \footnotesize

  \def\gaussiansbody{%
  \SceneWidths
  \begin{tabular}{@{}l *{9}{w{c}{\ColMN}}@{\hskip\dimexpr2\tabcolsep+\GroupGap\relax} *{2}{w{c}{\ColTT}}@{\hskip\dimexpr2\tabcolsep+\GroupGap\relax} *{2}{w{c}{\ColDB}}}
  \toprule
  \textbf{Dataset}
  & \GroupHead{f}{9}{\textbf{Mip-NeRF360}}
  & \GroupHead{m}{2}{\textbf{Tanks\&Temples}}
  & \GroupHead{l}{2}{\textbf{Deep Blending}} \\
  \cmidrule(l{\GroupL f}r{\GroupR f}){2-10} \cmidrule(l{\GroupL m}r{\GroupR m}){11-12} \cmidrule(l{\GroupL l}r{\GroupR l}){13-14}
  \textbf{Method}
  & bicycle & flowers & garden & stump & treehill & room & counter & kitchen & bonsai
  & truck & train
  & drjohnson & playroom \\
  \CMidrule
  DashGaussian~\cite{Chen2025DashGaussian} & 4.3M & 2.5M & 2.8M & 3.4M & 3.2M & 1.0M & 0.8M & 1.2M & 0.8M & 1.4M & 1.0M & 2.5M & 1.4M \\
  Taming-3DGS~\cite{Mallick2024Taming3DGS} & 0.8M & 0.6M & 1.9M & 0.5M & 0.8M & 0.2M & 0.3M & 0.5M & 0.4M & 0.3M & 0.4M & 0.4M & 0.2M \\
  ShorterSplatting~\cite{Liu2026ShorterSplatting} & 6.0M & 3.6M & 5.7M & 4.9M & 3.8M & 1.5M & 1.2M & 1.8M & 1.3M & 2.6M & 1.1M & 3.3M & 2.3M \\
  FastGS~\cite{Ren2026FastGS} & 0.5M & 0.4M & 0.7M & 0.4M & 0.4M & 0.2M & 0.2M & 0.4M & 0.3M & 0.3M & 0.2M & 0.3M & 0.2M \\
  SAD-GS~\cite{Lyu2026SADGS} & 5.3M & 5.1M & 4.9M & 4.8M & 5.1M & 1.8M & 1.7M & 1.6M & 1.7M & 3.0M & 2.2M & 2.1M & 1.6M \\
  LiteGS~\cite{Liao2026LiteGS} & 1.0M & 1.0M & 1.0M & 1.0M & 1.0M & 1.0M & 1.0M & 1.0M & 1.0M & 1.0M & 1.0M & 1.0M & 1.0M \\
  \textbf{InstantGS} & 2.2M & 2.1M & 2.0M & 2.1M & 2.0M & 0.8M & 0.7M & 0.7M & 0.8M & 1.0M & 0.7M & 1.0M & 0.7M \\
  \CMidrule
  3DGS~\cite{Kerbl2023GaussianSplatting} & 4.9M & 2.9M & 4.1M & 4.3M & 3.3M & 1.3M & 1.1M & 1.6M & 1.1M & 2.1M & 1.1M & 3.1M & 1.9M \\
  Faster-GS~\cite{Hahlbohm2026FasterGS} & 4.8M & 2.8M & 4.2M & 4.2M & 3.1M & 1.3M & 1.1M & 1.6M & 1.1M & 2.0M & 1.1M & 3.2M & 1.9M \\
  Taming-3DGS (Big) & 6.0M & 3.6M & 5.1M & 4.9M & 3.8M & 1.5M & 1.2M & 1.6M & 1.2M & 2.6M & 1.1M & 3.3M & 2.3M \\
  FastGS (Big) & 1.3M & 1.0M & 2.1M & 0.9M & 0.9M & 0.6M & 0.5M & 1.2M & 0.8M & 0.6M & 0.5M & 0.7M & 0.6M \\
  LiteGS (Quality) & 2.0M & 1.0M & 2.0M & 1.0M & 0.8M & 0.8M & 0.6M & 1.0M & 0.8M & 0.6M & 0.6M & 0.8M & 0.5M \\
  \textbf{InstantGS (Quality)} & 5.2M & 5.0M & 4.2M & 4.4M & 5.5M & 1.5M & 1.4M & 1.4M & 1.3M & 2.1M & 1.4M & 1.9M & 1.4M \\
  \CBottomrule
  \end{tabular}%
  }%
  \setlength{\tabcolsep}{0pt}\sbox0{\gaussiansbody}%
  \setlength{\tabcolsep}{\dimexpr(\textwidth-\wd0)/27\relax}%
  \gaussiansbody
\end{table*}

\end{document}